\documentclass[journal]{IEEEtran}
\usepackage{graphicx}
\usepackage{amsmath,amssymb}
\usepackage{booktabs,makecell,multirow}
\usepackage{cite}
\usepackage{url}
\usepackage[hidelinks,bookmarksnumbered]{hyperref}

\makeatletter
\let\IEEEsectionnumberformat\@seccntformat
\renewcommand{\@seccntformat}[1]{%
    \expandafter\ifx\csname #1\endcsname\subsubsection
    \else
        \IEEEsectionnumberformat{#1}%
    \fi
}
\renewcommand{\subsubsection}{%
    \@startsection{subsubsection}{3}{\z@}%
        {0ex plus 0.1ex minus 0.1ex}{0ex}{%
            \normalfont\normalsize\bfseries
            \def\@IEEEsectpunct{.\ }%
        }%
}
\renewcommand{\@IEEEfigurecaptionsepspace}{\vskip 0.35\baselineskip\relax}
\makeatother

\newcommand{\setexperimenttable}{%
    \vspace{0.35\baselineskip}%
    \linespread{1}\selectfont
    \small
    \setlength{\tabcolsep}{5pt}%
    \renewcommand{\arraystretch}{1.12}%
}

\def\scititle{Self-Refining Scene Memory toward Open-World Robot Autonomy}
\title{\scititle}
\author{%
    Mingjie Zhang$^{1\ast}$, Tengkai Zhuang$^{1\ast}$, Xinlu Yan$^{3}$, Chengkai Wu$^{1}$,\\
    Guiyong Zheng$^{4}$, Jinni Zhou$^{1}$, Jie Mei$^{3}$, Jun Ma$^{1}$, and Boyu Zhou$^{2\dagger}$%
    \thanks{$^\dagger$Corresponding author.}%
    \thanks{$^\ast$These authors contributed equally to this work.}%
    \thanks{$^{1}$Robotics and Autonomous Systems Thrust, The Hong Kong University of Science and Technology (Guangzhou), Guangzhou, China.}%
    \thanks{$^{2}$Department of Mechanical and Energy Engineering, Southern University of Science and Technology, Shenzhen, China.}%
    \thanks{$^{3}$School of Intelligent Science and Engineering, Harbin Institute of Technology, Shenzhen, China.}%
    \thanks{$^{4}$School of Artificial Intelligence, Sun Yat-sen University, Zhuhai, China.}%
    \thanks{Emails: \texttt{zagerzhang@gmail.com}, \texttt{zhouby@sustech.edu.cn}.}%
}

\begin{document}

% Keep the natural vertical spacing within each column.
\raggedbottom

\bstctlcite{ieee_author_list_control}

\IEEEaftertitletext{%
    \vspace{\dimexpr-\baselineskip-16pt\relax}%
    \noindent\begin{minipage}{\textwidth}
    \centering
    \includegraphics[width=\linewidth]{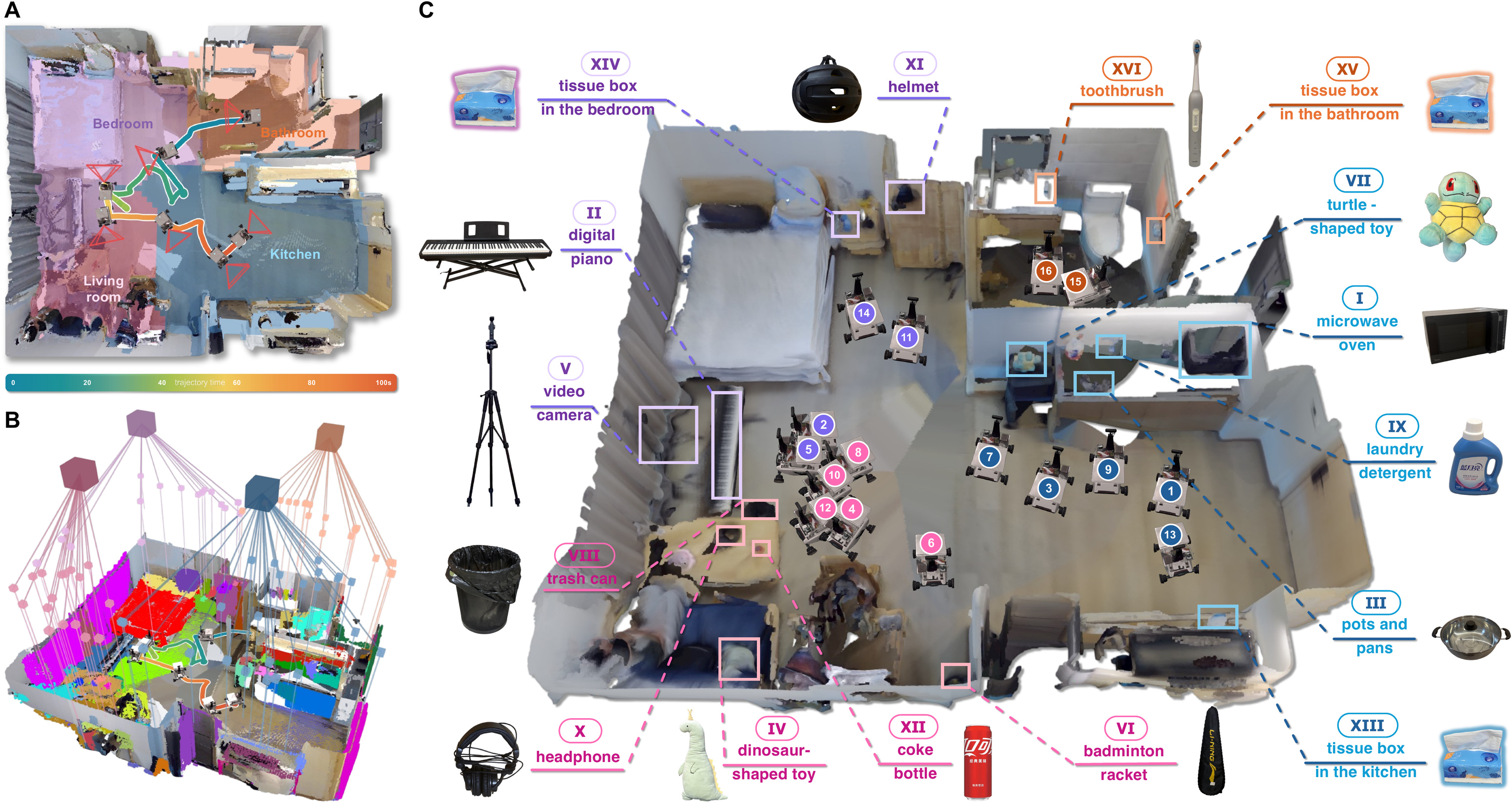}\par
    \makeatletter
    \def\@captype{figure}
    \makeatother
    \caption{
        \textbf{Autonomous scene-memory construction and reuse in an open-plan home.}
        (A) Exploration trajectory and functional regions. (B) 3D object--region memory. (C) Language-conditioned navigation tasks supported by the same evolving memory.
    }
    \label{fig:home}
\end{minipage}\par
    \vspace{4pt}%
}
\maketitle

\begin{abstract}
Persistent scene memory that organizes spatial and semantic knowledge is fundamental to long-term robot autonomy.
However, existing scene memories largely rely on passive observations, with limited ability to actively resolve their own knowledge gaps.
We present SMART (\textit{Self-refining Memory for Autonomous RoboTs}), a closed-loop framework for autonomous construction, maintenance, and refinement of open-vocabulary scene memory.
SMART uses a 3D object--region graph and extracts discriminative instance descriptors through mask-conditioned attentive readout of a single full-image encoding.
It maintains reliable object memories through context-debiased association, fragment merging, and evidence-based lifecycle updates, while organizing functional regions using reliable multi-view semantics.
To actively refine its memory, SMART jointly selects viewpoints to observe unexplored space, visually unobserved surfaces, and uncertain objects, organizing observations through its evolving region structure.
On Replica and ScanNet, SMART improves object-memory panoptic quality over the strongest baselines by 39.2\% and 131.1\%, respectively, achieving up to 4.3$\times$ the throughput of the fastest baseline.
In closed-loop exploration, SMART achieves the highest mean memory quality while traveling 11.7\% less than the shortest-distance baseline.
Real-world experiments demonstrate autonomous acquisition of 380 objects across nine functional regions in over 400~m$^2$ of unknown space. During a separate one-hour mission involving 22 object-level changes, SMART continuously updates the same memory without resets, achieving 95.1\% success across 184 navigation tasks.
\end{abstract}

\section{Introduction}
\label{sec:intro}

\IEEEPARstart{M}{emory} is the anchor of intelligence. It transforms fleeting sensory inputs into enduring mental models, allowing organisms to navigate and act in their environments with effortless fluency. For robots, a scene memory that accumulates and organizes spatial and semantic knowledge is pivotal to higher-level capabilities, including navigation, manipulation, and long-horizon planning~\cite{rosinol2020dsg,hovsg2024,honerkamp2024language,jiang2024roboexp,rana2023sayplan}. A domestic robot, for instance, relies on it to track household items across rooms over days. Recent advances in scene memory, particularly approaches that accommodate objects and concepts beyond predefined categories~\cite{hovsg2024,conceptgraphs2023,open3dsg2024,honerkamp2024language,jiang2024roboexp,dualmap2025,vlmaps2023}, have attracted growing attention across robotics and artificial intelligence communities.

However, robot intelligence requires more than passively accumulating observations within a scene memory; it further demands an online, closed-loop process in which the memory continuously evolves through self-directed sensing. Human cognition offers a natural example: humans selectively attend to novel objects and revisit uncertain regions, continuously updating their mental maps whenever ambiguity arises. In contrast, existing research has largely focused on constructing scene memory from accumulated sensory data~\cite{hovsg2024,conceptgraphs2023,open3dsg2024,point2graph2024}, with less attention to how the memory can actively drive its own refinement over time. Geometric coverage alone does not ensure complete and reliable scene knowledge: objects may remain undiscovered, while existing object memories may contain uncertain or outdated information. Consequently, memory completeness often remains an incidental byproduct of the robot's coverage rather than an explicit objective. To address this gap in long-duration autonomy, we advocate for a shift in the role of scene memory from a passive record to a self-refining core that steers perception and behavior. Realizing this shift raises three technical challenges.

First, a self-refining memory must update at the pace of robot action. Encoding object crops separately incurs costs that grow with the number of visible objects~\cite{hovsg2024,conceptgraphs2023,openmask3d2023,dualmap2025,conceptfusion2023}. Sharing image-level features reduces repeated encoding~\cite{vlmaps2023,openfusion2024,findanything2025}, but extracting discriminative instance descriptors from shared features remains challenging. Timely memory updates therefore require efficient encoding that preserves instance-level discrimination.

Beyond timely updates, the memory must continuously maintain and refine its internal state despite imperfect real-world perception and environmental changes. Shared background context, occlusion, and viewpoint changes can compromise cross-view object association, leading to fragmented memory entries or erroneous instance merging~\cite{hovsg2024,conceptgraphs2023,findanything2025}. The memory must therefore mitigate association errors, consolidate fragmented entries, and retire object states invalidated by environmental changes~\cite{conceptgraphs2023,dualmap2025,allu2024persistent}. At the region level, ambiguous semantic observations and unclear geometric boundaries make distinct functional regions difficult to identify~\cite{hovsg2024,point2graph2024,hydra2022,clio2024}. Without a reliable object--region memory, the robot lacks the trustworthy foundation necessary to steer subsequent sensing.

Finally, the memory must leverage its internal states and structure to refine itself independently. While existing exploration methods guide sensing through geometric coverage or spatial semantic uncertainty~\cite{fuel2021,cao2021tare,ssmi2023,segue2025}, these cues do not explicitly reveal which object memories are incomplete or unreliable. SCOUT~\cite{mao2026scoutsemanticscenecoverage} considers object-level uncertainty and relies on a prior 2D occupancy map, which limits its applicability to autonomous memory construction in unknown environments. Moreover, selecting observations locally~\cite{ssmi2023,segue2025,mao2026scoutsemanticscenecoverage} can overlook shared coverage among sensing demands and underutilize the region-level structure of memory, leading to redundant observations and unnecessary motion. The challenge is to identify memory gaps and coordinate the robot's observations to gather the missing evidence.

Here, we present SMART (\textit{Self-refining Memory for Autonomous RoboTs}), an open-vocabulary scene memory that recognizes its own knowledge gaps and actively acquires evidence to refine itself. Operating entirely onboard in real time, SMART continuously integrates incoming sensory observations, consolidates its internal state, and steers subsequent sensing through its evolving spatial-semantic structure. With an open-vocabulary three-dimensional scene graph (3DSG) as the structural foundation, SMART makes three technical contributions to self-refining scene memory.

\begin{itemize}
    \item \textbf{Single-pass instance semantic encoding.} Our analysis shows that discriminative instance semantics can be recovered from shared full-image features through appropriate feature aggregation. Motivated by this finding, we recast instance feature extraction as a single-pass attentive readout conditioned on instance masks, selectively extracting object-specific semantics without redundant per-crop encoding. This design substantially reduces the dependence of processing latency on the number of visible objects while preserving instance-level discrimination, enabling timely memory updates.

    \item \textbf{Reliable object--region memory consolidation.} To maintain reliable scene memory, we explicitly account for uncertainty and bias in incoming observations. At the object level, we suppress shared scene- and region-level context to improve cross-view instance association, and merge fragmented entries by exploiting voxel-level competition and repeated association ambiguity. Accumulated existence evidence further allows the memory to retain valid objects and remove outdated entries as the environment evolves. At the region level, rather than treating all views as equally informative, we assess and integrate semantic evidence according to its reliability, enabling the identification of distinct functional regions even in the absence of explicit geometric boundaries.

    \item \textbf{Hierarchical memory-driven active sensing.} To close the loop, the memory actively directs sensing using its instance-level states and region-level structure. Beyond geometric frontiers and visually unobserved surfaces, the memory derives object-specific sensing demands from existence beliefs and cross-view feature consistency. It jointly selects a compact set of viewpoints to address these heterogeneous demands, while exploiting its evolving region structure for inter-region sequencing and intra-region viewpoint refinement.
\end{itemize}

We evaluate SMART through fixed-observation benchmarks, closed-loop exploration, and physical-robot experiments. On Replica and ScanNet, SMART improves object-memory panoptic quality over the strongest baselines by 39.2\% and 131.1\%, respectively, while achieving up to 4.3$\times$ the throughput of the fastest baseline. On MP3D, SMART improves region-memory panoptic quality over the strongest baseline by 57.0\% and 136.9\% under geometry-only and semantic-aware evaluation, respectively. Across seven unknown indoor scenes, SMART achieves the highest mean memory quality on all primary metrics with 11.7\% less travel than the shortest-distance baseline. Real-world experiments demonstrate autonomous acquisition of 380 objects across nine functional regions in over 400~m$^2$ of unknown space, with the same memory supporting 21 successful navigation tasks. During a separate one-hour mission involving 22 object-level changes, SMART continuously revises its memory without resets, achieving 95.1\% success across 184 navigation tasks. Together, these results demonstrate the capability of self-refining scene memory to steer robot perception and action throughout extended operation.

\section{Related Work}
\label{sec:related-work}

\subsection{Open-Vocabulary Scene Representation}

Hierarchical 3D scene graphs organize geometry and semantics into objects, places, and rooms~\cite{armeni2019scenegraph,rosinol2020dsg,hydra2022}. Recent scene representation methods incorporate vision-language embeddings to enable semantic description and querying beyond predefined categories~\cite{open3dsg2024}. ConceptGraphs~\cite{conceptgraphs2023} associates segmented RGB-D observations across views and fuses their geometry and CLIP~\cite{clip2021} descriptors. OpenMask3D~\cite{openmask3d2023} uses visibility to select views of each 3D instance and pools CLIP descriptors from multiscale crops. HOV-SG~\cite{hovsg2024} combines CLIP embeddings of the full frame, bounding-box crop, and isolated mask. ConceptFusion~\cite{conceptfusion2023} independently encodes the full image and region crops, fusing global and local descriptors to construct pixel-aligned features. Cropping gives the encoder a focused view of each object, at the cost of repeated inference across instances and, in some approaches, across crops of the same instance.

Full-image feature sharing reduces repeated encoding across object instances. VLMaps~\cite{vlmaps2023} projects LSeg~\cite{li2022lseg} features into a spatial map. Such dense representations preserve spatial detail at the cost of storing features at many locations. Open-Fusion~\cite{openfusion2024} integrates SEEM~\cite{seem2023} region embeddings with a volumetric reconstruction. FindAnything~\cite{findanything2025} averages shared dense CLIP features over pixels assigned to each tracked segment, storing one descriptor per segment in its volumetric submaps. However, extracting discriminative instance descriptors from shared image features remains challenging.

In contrast, SMART employs mask-conditioned attentive readout to extract discriminative instance descriptors from shared full-image features without repeated per-crop encoding.

\subsection{Persistent Scene Memory}

Object-centric mapping requires an observation to be associated with the correct instance across viewpoints. ConceptGraphs~\cite{conceptgraphs2023} associates observations using geometric and semantic similarity, while HOV-SG~\cite{hovsg2024} merges geometrically overlapping 3D segments and aggregates their semantic features. Occlusion, changing viewpoints, and shared background context can weaken these cues and lead to fragmented tracks or incorrect associations. OpenVox~\cite{openvox2025} maintains a probabilistic instance-level voxel representation, RAZER~\cite{razer2025} aggregates evidence across space and time for panoptic reconstruction, and OVI-MAP~\cite{ovimap2026} integrates class-agnostic instances incrementally before assigning semantic descriptors. However, updating individual entries does not resolve fragmentation when observations of the same object are assigned to separate entries.

When a previously observed object moves, disappears, or reappears, the memory must also revise its stored state. Dynamic Scene Graphs~\cite{rosinol2020dsg} provide a hierarchy for representing dynamic environments. DualMap~\cite{dualmap2025} checks object states and updates its open-vocabulary map during navigation, and Allu \emph{et al.}~\cite{allu2024persistent} first build a geometric map and then monitor object changes within it. Reliable memory maintenance requires assessing whether an object remains at its stored location and whether further observations are needed.

At the region level, Bormann \emph{et al.}~\cite{bormann2016} compare occupancy-map segmentation methods based on distance transforms, Voronoi graphs, and morphology. Hydra~\cite{hydra2022} partitions a free-space graph using clearance and connectivity, HOV-SG~\cite{hovsg2024} uses wall cues in a top-down projection, and IRS~\cite{irs2025} uses LiDAR-derived room priors to organize the scene graph. Clio~\cite{clio2024} groups scene elements according to a specified task, while Point2Graph~\cite{point2graph2024} infers structure from a scene-level reconstruction. In open-plan interiors, distinct functional areas can share continuous free space. With few physical cues to their boundaries, online partitioning must combine semantic observations that may be ambiguous or span multiple areas.

SMART uses context-debiased association and fragment merging to maintain cross-view instance consistency. Accumulated existence evidence governs confirmation and removal, and sufficiently uncertain entries can prompt targeted observations. At the region level, SMART integrates reliable multi-view semantics into an evolving free-space topology to identify task-independent functional regions, even in open-plan spaces.

% Queue the double-column overview figure for the top of the next page.
\begin{figure*}[t]
    \centering
    \includegraphics[width=0.94\textwidth]{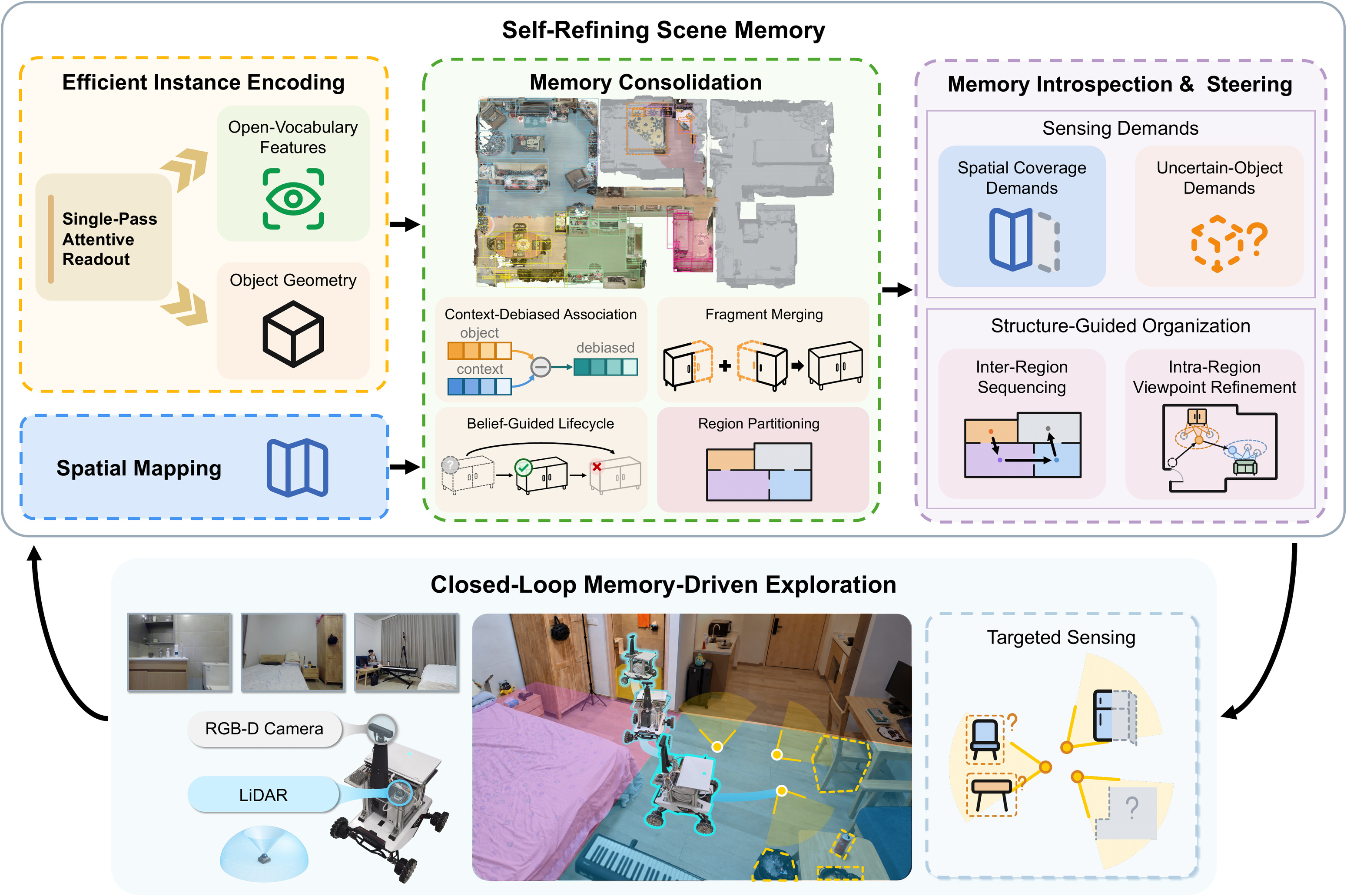}
    \caption{
        \textbf{Overview of SMART.}
        Online object--region memory maintenance and memory-driven active sensing form a closed loop. The evolving memory directs subsequent observations, which in turn refine it.
    }
    \label{fig:overview}
\end{figure*}

\subsection{Active Perception and Exploration}

Traditional exploration methods primarily pursue geometric coverage. Frontier-based exploration~\cite{yamauchi1997frontier} targets boundaries between known and unknown space, while FUEL~\cite{fuel2021} and TARE~\cite{cao2021tare} improve coverage efficiency through hierarchical planning. STAR-Searcher~\cite{starsearcher2024} further incorporates surface inspection to support target detection. Semantic exploration extends geometric objectives by considering semantic uncertainty or information gain~\cite{ssmi2023,segue2025}, while object-goal navigation exploits semantic cues for target search~\cite{vlfm2024,apexnav2026}. However, these objectives do not explicitly characterize the existence or identity uncertainty of individual object memories. Recent methods leverage structured scene representations to guide target-specific exploration~\cite{findanything2025}, revisit ambiguous objects using a prior 2D occupancy map~\cite{mao2026scoutsemanticscenecoverage}, or infer unobserved semantic structure~\cite{tang2025asp}. In initially unknown environments, self-refining scene memory requires both the representation and its sensing demands to evolve online.

Beyond determining what to observe, active exploration requires efficient viewpoint selection and organization. Next-best-view and receding-horizon methods select observations based on local information gain or utility~\cite{bircher2016receding,volumetric_semantic2021}, while hierarchical exploration methods coordinate global visitation and local observation planning~\cite{fuel2021,cao2021tare,falcon2024,starsearcher2024}. However, optimizing the visitation order of a fixed viewpoint set cannot eliminate redundant viewpoints that cover the same sensing demands.

In contrast, SMART derives sensing demands from geometric frontiers, visually unobserved surfaces, and uncertain object memories. It jointly selects a compact set of viewpoints through set-cover optimization and leverages its evolving functional regions to coordinate observations across spatial scales, closing the loop between memory refinement and active sensing.

\section{Overview}
\label{sec:methods}

\subsection{Problem Formulation}
\label{sec:problem}

We consider a mobile robot equipped with LiDAR and an RGB-D camera operating in initially unknown and potentially changing environments. Through interaction with its surroundings, the robot incrementally acquires spatial and semantic information to construct and update its scene memory.

The scene memory comprises an incremental metric map, an object memory pool $\mathcal{M}^{o}$, and an open-vocabulary object--region graph $\mathcal{G}=(\mathcal{V}^{o}\cup\mathcal{V}^{r},\mathcal{E}^{or})$. The metric map distinguishes free, occupied, and unknown space, while the memory pool maintains both confirmed entries and object hypotheses. Confirmed entries constitute the object nodes $\mathcal{V}^{o}\subseteq\mathcal{M}^{o}$, storing instance geometry, open-vocabulary descriptors, and existence beliefs. Region nodes $\mathcal{V}^{r}$ represent spatially connected functional areas, and edges $\mathcal{E}^{or}\subseteq\mathcal{V}^{o}\times\mathcal{V}^{r}$ encode object-to-region membership. Our objective is to enable the scene memory to continuously improve its completeness and reliability while adapting to environmental changes. To this end, the memory must use its internal states and structure to guide subsequent sensing toward unresolved knowledge gaps while reducing redundant observations and motion.

\begin{figure*}[t]
    \centering
    \includegraphics[width=0.94\textwidth]{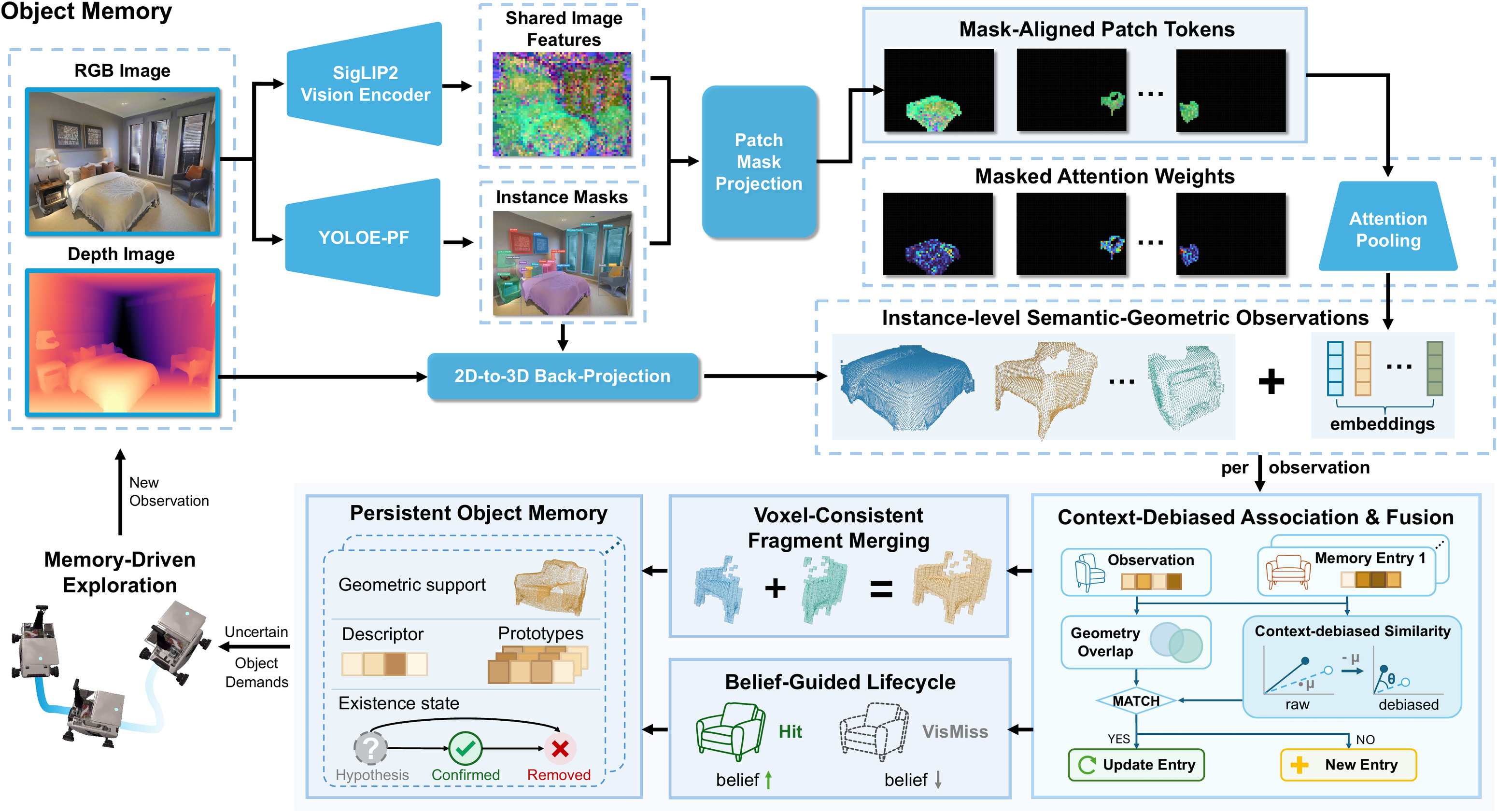}
    \caption{
        \textbf{Online object memory maintenance.}
        The upper panel shows single-pass attentive readout and depth back-projection. The lower panel shows context-debiased association, voxel-consistent fragment merging, and belief-guided lifecycle updates.
    }
    \label{fig:object-memory-method}
\end{figure*}

\subsection{System Architecture}
\label{sec:architecture}

SMART realizes self-refining scene memory through two coupled processes operating entirely onboard the robot (Fig.~\ref{fig:overview}). Online object--region memory maintenance (Sec.~\ref{sec:memory}) integrates LiDAR measurements into the metric map and extracts instance descriptors from RGB-D observations through single-pass attentive readout. Object entries are continuously consolidated through context-debiased association, fragment merging, and belief-guided lifecycle updates, while reliable multi-view semantics guide functional region partitioning.

Memory-driven active sensing (Sec.~\ref{sec:observation}) derives sensing demands from geometric frontiers, visually unobserved surfaces, and uncertain object memories. SMART jointly selects viewpoints to address these demands and organizes observations through inter-region sequencing and intra-region viewpoint refinement. Newly acquired observations continuously update the same memory, closing the loop between memory refinement and active sensing. When no executable sensing goal remains, active acquisition pauses, while memory maintenance continues during downstream tasks such as language-conditioned navigation.

\section{Online Object--Region Memory Maintenance}
\label{sec:memory}

SMART maintains its object--region memory through two complementary processes. At the object level, it combines instance descriptors and geometry from each RGB-D frame to update persistent object entries (Fig.~\ref{fig:object-memory-method}). At the region level, it integrates reliable multi-view semantics on an incrementally updated free-space topology graph and links confirmed objects to the resulting regions (Fig.~\ref{fig:region-memory-method}).

\subsection{Single-Pass Attentive Readout}
\label{sec:features}

Instance descriptors encode the semantics of object memory entries and must distinguish different object instances. Encoding individual object crops separately incurs computation that grows with the number of instances, whereas sharing image-level features risks mixing neighboring objects and background context into the target representation. Our key observation is that tokens from a single full-image vision encoder already contain discriminative instance semantics. The challenge is to recover these semantics selectively for each object.

Given an RGB-D observation $(I,D)$, the RGB image $I$ feeds two processing branches. YOLOE in prompt-free mode (YOLOE-PF)~\cite{yoloe2025} produces $N$ instance masks $\{M^n\}_{n=1}^{N}$, and the vision--language encoder SigLIP2~\cite{siglip2} encodes the full image once. We resize and discretize each instance mask onto the patch grid to obtain $\widetilde{M}^{n}$, which conditions SigLIP2's pretrained multihead attention pooling (MAP) head (Fig.~\ref{fig:object-memory-method}, top). The resulting descriptor $\mathbf{f}^{n}$ is computed as
\begin{equation}
\begin{aligned}
\mathbf{Z}&=E_{\mathrm{vision}}(I)
=\{\mathbf{z}_{u}\}_{u\in\mathcal{U}},\\
\mathbf{f}^{n}&=\operatorname{norm}\!\left[
H_{\mathrm{MAP}}(\mathbf{Z};\widetilde{M}^{n})
\right],
\end{aligned}
\label{eq:pooling}
\end{equation}
where $E_{\mathrm{vision}}$ denotes the vision encoder, $\mathcal{U}$ is the patch-grid index set, $H_{\mathrm{MAP}}$ is the mask-conditioned MAP head, and $\operatorname{norm}$ denotes L2 normalization.

The mask restricts feature aggregation to instance-aligned patches, whose tokens already incorporate full-image context through self-attention. Unlike uniform feature averaging within each view in FindAnything~\cite{findanything2025}, SMART uses the MAP head to assign content-dependent attention weights to the selected tokens. Descriptors for all detected instances are extracted in a single batch from the shared token map.

The instance masks are back-projected using the depth image $D$ to recover their 3D geometric support, which is further refined through DBSCAN clustering and voxel downsampling. Each instance observation is represented as $\hat{o}^{n}=(\hat{\mathcal{P}}^{n},\mathcal{K}^{n},\mathbf{f}^{n})$, where $\hat{\mathcal{P}}^{n}$ is the processed point cloud, $\mathcal{K}^{n}$ is its set of occupied voxel keys, and $\mathbf{f}^{n}$ is the corresponding semantic descriptor. These observations provide geometric and semantic evidence for subsequent object association, multi-view fusion, and belief-guided lifecycle updates.

\subsection{Object Memory Consolidation}
\label{sec:objects}

To remain trustworthy under imperfect perception and environmental dynamics, SMART maintains an object memory pool $\mathcal{M}^{o}=\{O^{1},\ldots,O^{K}\}$, including both confirmed entries and hypotheses. Each entry $O^{k}=(\mathcal{S}^{k},\bar{\mathbf{f}}^{k},\mathcal{Z}^{k},L^{k},\ell^{k})$ maintains voxel geometry $\mathcal{S}^{k}$, a fused open-vocabulary descriptor $\bar{\mathbf{f}}^{k}$, a prototype bank $\mathcal{Z}^{k}$ of representative descriptors, existence log-odds $L^{k}$, and a lifecycle state $\ell^{k}$. SMART updates and consolidates these entries through context-debiased association, voxel-consistent fragment merging, and belief-guided lifecycle management (Fig.~\ref{fig:object-memory-method}, bottom).

\subsubsection{Context-debiased association and fusion}
\label{sec:association-method}
Vision--language descriptors capture both object appearance and surrounding context, making distinct objects in similar environments difficult to distinguish across views. We therefore use context debiasing before association to suppress components shared across the scene and, when available, within the current region. Let $(\boldsymbol{\mu}_{g},\boldsymbol{\sigma}_{g})$ and $(\boldsymbol{\mu}_{r},\boldsymbol{\sigma}_{r})$ denote the running per-dimension means and standard deviations of global and regional observation descriptors, respectively. We update the means and variances using exponential moving averages. When both sets of statistics are available, we define
\begin{equation}
\psi(\mathbf{f},r)=
\frac{\mathbf{f}-\boldsymbol{\mu}_{g}-\boldsymbol{\mu}_{r}}
{\sqrt{(\boldsymbol{\sigma}_{g}^{2}+\boldsymbol{\sigma}_{r}^{2})/2+\epsilon}},
\label{eq:association}
\end{equation}
where operations are element-wise and $\epsilon>0$ ensures numerical stability. Regional context is determined by the nearest region center. When only one set of statistics is available, we use its mean and variance for standardization. When neither set is available, we compute cosine similarity directly from the original descriptors.

For observation $n$ and memory entry $k$, geometric overlap and context-debiased appearance similarity are defined as
\begin{align}
g_{nk}&=\frac{|\mathcal{K}^{n}\cap\mathcal{S}^{k}|}{|\mathcal{K}^{n}|},\label{eq:geometric_overlap}\\
a_{nk}&=\operatorname{cos}\!\left(\psi(\mathbf{f}^{n},r(n)),\psi(\bar{\mathbf{f}}^{k},r(n))\right),\label{eq:appearance_similarity}
\end{align}
where $\mathcal{S}^{k}$ contains the voxels assigned to entry $k$ under the competitive ownership rule described below, and $r(n)$ denotes the regional context of the incoming observation, shared by both descriptors during debiasing. Among available entries satisfying $g_{nk}\geq\tau_g$ and $a_{nk}\geq\tau_a$, we select the one maximizing $s_{nk}=\lambda_g g_{nk}+\lambda_a a_{nk}$. Each entry can match at most one observation per frame. If no valid match exists, the observation initializes a new hypothesis.

Matched observations update both geometric and semantic evidence. The fused descriptor at frame $t$ is updated as
\begin{equation}
\bar{\mathbf{f}}_{t}^{k}=\operatorname{norm}\!\left(W_{t-1}^{k}\bar{\mathbf{f}}_{t-1}^{k}+w_t^n\mathbf{f}^{n}\right),
\label{eq:object_feature_fusion}
\end{equation}
where $w_t^n=|\hat{\mathcal{P}}^{n}|$ weights each observation by its number of valid 3D points, and $W_t^k=W_{t-1}^k+w_t^n$ is the accumulated weight. Each entry also maintains a bounded prototype bank $\mathcal{Z}^{k}=\{\mathbf{z}_{k,a}\}_{a=1}^{N_k}$, with $N_k\leq N_{\mathrm{proto}}$. If the maximum cosine similarity between an incoming descriptor and the stored prototypes exceeds $\tau_{\mathrm{proto}}$, SMART replaces the most similar prototype only when the new observation has more 3D support points than the observation that produced that prototype. If no stored prototype exceeds the similarity threshold, SMART adds the descriptor when capacity permits or replaces the prototype with the highest mean cosine similarity to all other stored prototypes when the bank is full. The fused descriptor supports association and open-vocabulary retrieval, while the prototype bank preserves diverse cross-view appearances for subsequent identity-uncertainty estimation.

\subsubsection{Voxel-consistent fragment merging}
\label{sec:fragment-merging}
Even with context debiasing, frame-wise association can fragment a single physical object into multiple memory entries. Competition for shared geometric support and repeated association ambiguity provide complementary evidence of fragmentation. We exploit these cues to identify candidate pairs for merging.

The first cue arises when multiple object entries compete for the same voxels. For each occupied voxel $v$, ownership evidence $\xi_{v,t}^{k}$ accumulates from observations associated with entry $k$. The voxels assigned to entry $k$ are $\mathcal{S}^{k}=\{v\mid k=\arg\max_j\xi_{v,t}^{j}\}$. Each voxel has a single owner, and the evidence for competing entries is retained. For a pair $(O^i,O^j)$, let $N_{ij}^{\mathrm{vox}}$ denote the number of voxels for which the pair comprises the two strongest ownership hypotheses. The voxel competition ratio is defined as
\begin{equation}
\rho_{ij}^{\mathrm{vox}}=\frac{N_{ij}^{\mathrm{vox}}}{\max(|\mathcal{S}^{i}|,|\mathcal{S}^{j}|)}.
\label{eq:voxel_competition}
\end{equation}
The pair becomes a merge candidate when both $N_{ij}^{\mathrm{vox}}\geq N_{\min}^{\mathrm{vox}}$ and $\rho_{ij}^{\mathrm{vox}}\geq\tau_{\mathrm{vox}}$ hold. Persistent competition also makes the pair a merge candidate if its historical peak ratio reaches $\tau_{\mathrm{vox}}$, voxel competition has been recorded in multiple updates, and at least one voxel is still contested in the current update.

The second cue arises from repeated association ambiguity, where fragmented entries repeatedly compete to explain the same incoming observation. SMART increments a pairwise ambiguity count whenever two entries rank as the two highest-scoring association candidates and both satisfy the geometric-overlap requirement. The pair becomes a merge candidate when this count reaches its threshold.

Candidates identified through either cue undergo a common verification procedure. SMART rejects pairs with insufficient observation history, embedding similarity below $\tau_{\mathrm{merge}}$, or repeated evidence that the two entries were observed together as distinct instances. For each verified pair, the entry with larger geometric support absorbs the other, consolidating voxel ownership, geometry, and prototype banks. Descriptors are fused according to Eq.~\eqref{eq:object_feature_fusion}, and existence log-odds are combined in proportion to geometric support. The retained entry remains \emph{Confirmed} if either entry was already \emph{Confirmed}, and the absorbed entry is removed from the memory pool.

\begin{figure*}[t]
    \centering
    \includegraphics[width=\textwidth]{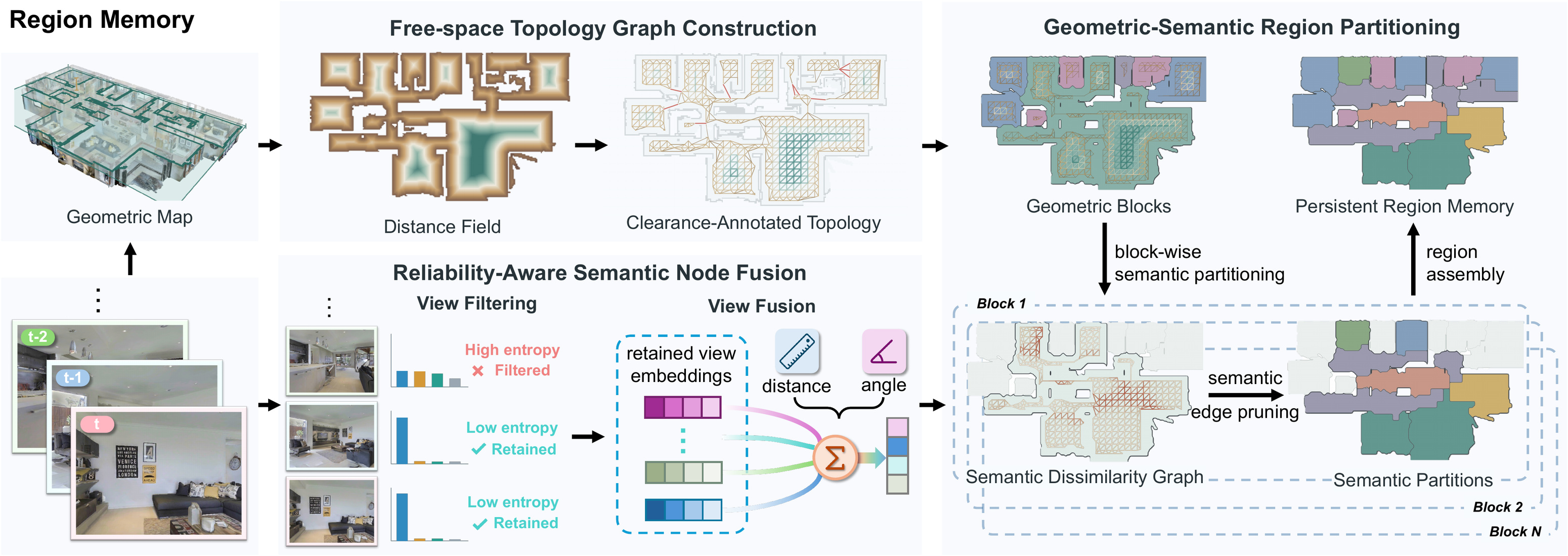}
    \caption{
        \textbf{Reliability-aware region partitioning.}
        Free-space topology construction, reliability-aware semantic fusion, and distribution-aware partitioning organize explored space into functional regions.
    }
    \label{fig:region-memory-method}
\end{figure*}

\subsubsection{Belief-guided lifecycle}
\label{sec:object-lifecycle}
Association and fragment merging maintain object identity across observations. Newly initialized entries may arise from erroneous detections, and previously confirmed entries may become obsolete as the environment evolves. We therefore maintain an existence belief for each entry by accumulating observational evidence.

An association match provides positive evidence (\emph{Hit}). An unmatched \emph{Hypothesis} receives negative evidence (\emph{VisMiss}) only when its stored geometric support lies within the camera FoV and reliable sensing range and is not substantially occluded. For an unmatched \emph{Confirmed} entry, the observed depth must also indicate that its expected support has been cleared. Other unmatched observations are inconclusive (\emph{Unobserved}).

Following the log-odds formulation of probabilistic mapping~\cite{elfes1989occupancy}, the existence belief is updated as
\begin{equation}
\begin{aligned}
L_t^k&=\operatorname{clip}\!\left(L_{t-1}^k+\Delta L_t^k\right),\\
\Delta L_t^k&=\begin{cases}
\Delta L_{\mathrm{hit}}, & \mathrm{Hit},\\
\Delta L_{\mathrm{miss}}, & \mathrm{VisMiss},\\
0, & \mathrm{Unobserved},
\end{cases}\\
p_t^k&=\operatorname{sigmoid}(L_t^k),
\end{aligned}
\label{eq:existence}
\end{equation}
where $t$ indexes entry updates, $\operatorname{clip}$ clamps the log-odds to the configured bounds, and $p_t^k$ denotes the probability that the object remains present at its stored geometric support, with $\operatorname{sigmoid}(x)=1/(1+e^{-x})$. The increments $\Delta L_{\mathrm{hit}}>0$ and $\Delta L_{\mathrm{miss}}<0$ encode positive and negative evidence, respectively.

New entries are initialized as \emph{Hypothesis} with prior log-odds $L_{\mathrm{prior}}$. A hypothesis is promoted to \emph{Confirmed} when $p_t^k>0.5$ and its existence entropy satisfies $h_k^{\mathrm{exist}}<\tau_{\mathrm{exist}}$ (Eq.~\eqref{eq:uncertainty}). Once confirmed, an entry retains that state until removal. Entries are removed from $\mathcal{M}^{o}$ when $p_t^k\leq\tau_{\mathrm{remove}}$, allowing negative evidence to accumulate before removal. Hypotheses satisfying neither criterion remain in memory pending further evidence, with high-entropy hypotheses prompting active existence verification. Confirmed entries constitute the persistent object nodes $\mathcal{V}^{o}$ and continue to be verified as new observations arrive. The uncertainty maintained within object memory provides internal feedback for subsequent sensing (Sec.~\ref{sec:observation}).

\subsection{Reliability-Aware Region Partitioning}
\label{sec:regions}

Beyond object-level memory, persistent scene memory requires region-level organization. In open-plan environments, functionally distinct areas often lack explicit physical boundaries, making semantic information essential for region partitioning. However, semantic evidence from individual views can be ambiguous, particularly when multiple functional areas appear in the same observation. We therefore maintain a free-space topology graph and refine it into functional regions by integrating reliable multi-view semantic evidence (Fig.~\ref{fig:region-memory-method}).

\subsubsection{Free-space topology graph construction}
\label{sec:region-topology}
We incrementally construct a sparse topology graph $\mathcal{T}=(\mathcal{N},\mathcal{A})$ over the explored free space. The graph is constructed on a horizontal slice above typical furniture height to retain structural boundaries while reducing interference from floor and furniture. Nodes $\mathcal{N}$ are sampled from free space, and edges $\mathcal{A}$ are collision-free Delaunay connections. Using a distance field, we assign each edge $e_{ij}$ a minimum-clearance score \mbox{$w_{ij}=\min_{\mathbf{x}\in\gamma_{ij}}d_{\mathrm{clr}}(\mathbf{x})$}, where $d_{\mathrm{clr}}(\mathbf{x})$ denotes obstacle clearance and $\gamma_{ij}$ connects nodes $i$ and $j$. Small values indicate geometric bottlenecks such as doorways. A separate navigation graph $\mathcal{G}^{\mathrm{nav}}$, aligned with the robot's navigation plane, provides A* path-cost estimates for subsequent observation planning.

\begin{figure*}[t]
    \centering
    \includegraphics[
        width=0.94\textwidth,
        height=0.60\textheight,
        keepaspectratio
    ]{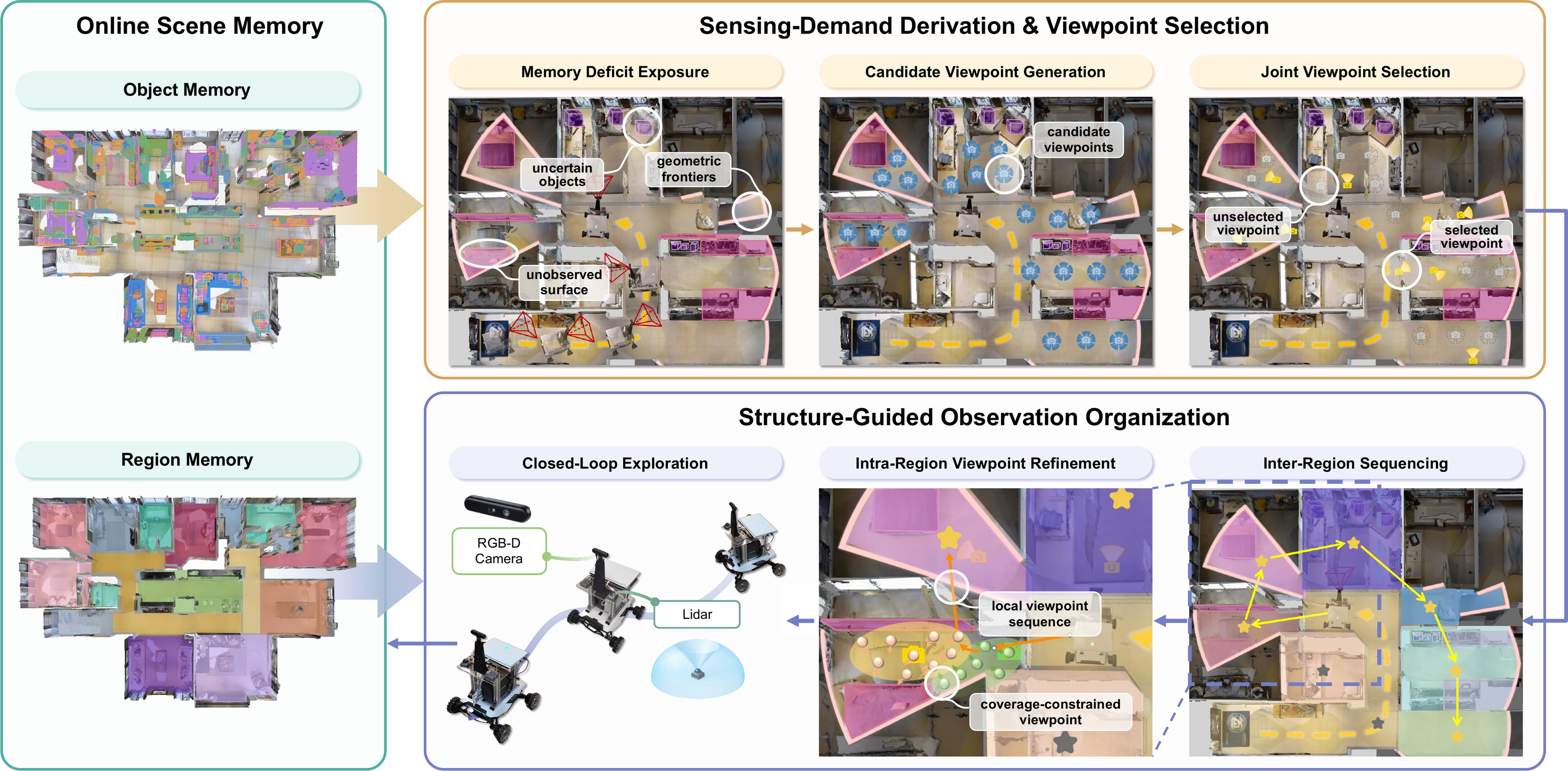}
\caption{
    \textbf{Memory-driven active sensing.}
    The online object--region memory supplies sensing demands for candidate viewpoint generation and joint selection. Its region structure guides observation planning and closed-loop execution. Yellow and gray symbols denote selected and unselected viewpoints, respectively.
}
\label{fig:exploration-method}
\end{figure*}

\subsubsection{Reliability-aware semantic node fusion}
\label{sec:region-semantic-fusion}
Individual views may contain nondiscriminative content such as floor patches or cover multiple functional areas, making their semantic evidence ambiguous. We reuse the shared image representation from the visual frontend and remove floor patches before mask-based pooling to obtain a view descriptor $\mathbf{e}_v$. We compare the view descriptor $\mathbf{e}_v$ with SigLIP2 text embeddings $\{\mathbf{r}_k\}_{k=1}^{K_r}$ of predefined region categories to compute the category distribution and its normalized entropy
\begin{align}
p_v(k)&=\frac{\exp(\ell_{vk})}{\sum_{k'=1}^{K_r}\exp(\ell_{vk'})},\label{eq:region_view_distribution}\displaybreak[1]\\
H(\mathbf{p}_v)&=-\frac{1}{\log K_r}\sum_{k=1}^{K_r}p_v(k)\log p_v(k),\label{eq:region_view_entropy}
\end{align}
where $\ell_{vk}$ is the similarity logit under the native SigLIP2 scaling. Views with $H(\mathbf{p}_v)>\tau_H$ are excluded from region-level semantic fusion.

Since viewing geometry further affects semantic reliability, we fuse the retained descriptors at each topology node $i$ as
\begin{equation}
\mathbf{h}_i=\operatorname{norm}\!\left(\sum_{v\in\widehat{\mathcal{O}}_i}\omega^{\mathrm{dist}}_{iv}\omega^{\mathrm{ang}}_{iv}\mathbf{e}_v\right),
\label{eq:region_node_fusion}
\end{equation}
where $\widehat{\mathcal{O}}_i$ contains reliable views from which node $i$ is geometrically visible. The distance weight $\omega^{\mathrm{dist}}_{iv}$ downweights observations that are too near or too far, while the angular weight $\omega^{\mathrm{ang}}_{iv}$ favors observations in which the node is closer to the optical axis. The resulting embedding $\mathbf{h}_i$ summarizes the accumulated semantic evidence at node $i$ (Fig.~\ref{fig:region-memory-method}, lower center). When no reliable view is available, a node retains its existing embedding or remains without a semantic descriptor.

\subsubsection{Distribution-aware region partitioning}
\label{sec:region-partition}
Region partitioning first identifies geometric bottlenecks by removing edges with $w_{ij}<\tau_w$, yielding connected geometric blocks. Small components are absorbed into neighboring larger blocks according to topology and clearance-based affinity. These blocks establish spatially coherent partitions but cannot resolve functional boundaries within connected open-plan space.

Within each block, we compare node embeddings $\mathbf{h}_i$ with region-category text embeddings to obtain category distributions $\mathbf{s}_i$. Retaining the full distribution rather than its Top-1 label preserves semantic uncertainty. For neighboring nodes $i$ and $j$, we define the base semantic edge score $d_{ij}=1-\mathbf{s}_i^{\top}\mathbf{s}_j$ and node confidence $q_i=\max_k s_i(k)$. The confidence-aware edge score is
\begin{equation}
\delta_{ij}=\max(0,d_{ij})\bigl[1+\alpha(1-\min(q_i,q_j))\bigr].
\label{eq:region_edge_score}
\end{equation}
The base score is small when both nodes strongly support the same functional category. The coefficient $\alpha\geq0$ controls the strength of the low-confidence penalty, reducing the likelihood that uncertain semantic evidence bridges distinct functional regions.

Edges with $\delta_{ij}\geq\tau_s$ are removed, and the remaining connected components form semantic partitions. Small components are absorbed into adjacent regions through topology-constrained refinement. This block-wise process preserves spatial connectivity while allowing functional boundaries to emerge from accumulated evidence without prescribing the number of regions (Fig.~\ref{fig:region-memory-method}, lower right).

The resulting partitions form the persistent region-memory set $\mathcal{M}^{r}=\{R^1,\ldots,R^M\}$, with each entry represented as $R^m=(\mathbf{c}_m,\mathbf{h}_m^r,y_m^r,\mathcal{F}_m)$, where $\mathbf{c}_m$ is the clearance-weighted center, $\mathbf{h}_m^r$ the normalized mean embedding of its topology nodes, $y_m^r$ the inferred functional label, and $\mathcal{F}_m$ the ground-plane footprint. While the predefined vocabulary supports partitioning and evaluation, the stored embedding enables open-vocabulary retrieval. Regions are matched across updates by footprint overlap and center distance to preserve their temporal identities. The resulting regions constitute $\mathcal{V}^{r}$, and confirmed objects are attached through spatial footprint membership, completing the online object--region graph. This structure enables subsequent sensing coordination across spatial scales (Sec.~\ref{sec:observation}).

\section{Memory-Driven Active Sensing}
\label{sec:observation}

To continuously refine itself, SMART turns gaps in its current memory into actionable sensing demands, jointly selects viewpoints to address them, and uses its evolving region structure to organize observations across spatial scales (Fig.~\ref{fig:exploration-method}). Newly acquired evidence updates the memory and determines subsequent sensing demands, closing the loop between memory and action.

\subsection{Introspective Sensing-Demand Derivation}
\label{sec:demands}

To build and refine itself from scratch in unknown environments, the memory must both discover new entities and resolve ambiguities within already observed ones. The memory represents these deficits as the union of three spatial sensing-demand sets
\begin{equation}
    \mathcal{Y}
    =
    \mathcal{Y}^{f}
    \cup
    \mathcal{Y}^{u}
    \cup
    \mathcal{Y}^{o},
    \label{eq:sensing-demands}
\end{equation}
where geometric-frontier demands $\mathcal{Y}^{f}$ mark boundaries between known free space and unknown space, unobserved-surface demands $\mathcal{Y}^{u}$ target LiDAR-mapped surfaces that the limited-FoV RGB-D camera has yet to observe, and uncertain-object demands $\mathcal{Y}^{o}$ verify memory entries whose existence or cross-view identity remains uncertain (Fig.~\ref{fig:exploration-method}, upper row).

Uncertain-object demands target previously observed objects that require further evidence to verify their existence or identity. For an object memory entry $O^{k}$, the belief-guided lifecycle model maintains an existence probability $p^{k}$, while the prototype bank $\mathcal{Z}^{k}=\{\mathbf{z}_{k,a}\}$ preserves representative descriptors observed from distinct views. We use these states to define existence and identity uncertainty
\begin{equation}
\begin{aligned}
    h_{k}^{\mathrm{exist}}
    &=
    -p^{k}\log_{2}p^{k}
    -(1-p^{k})\log_{2}(1-p^{k}),\\
    h_{k}^{\mathrm{id}}
    &=
    \frac{
    1-\min_{a<b}
    \cos(\mathbf{z}_{k,a},\mathbf{z}_{k,b})
    }{2},
    \quad |\mathcal{Z}^{k}|\geq2.
\end{aligned}
\label{eq:uncertainty}
\end{equation}
Existence uncertainty is high when the accumulated evidence leaves the object's presence unresolved. Identity uncertainty measures the disagreement between the least similar pair of representative descriptors, indicating potential inconsistencies in cross-view object identity.

A hypothesis generates an existence-related demand when $h_k^{\mathrm{exist}}\geq\tau_{\mathrm{exist}}$. A confirmed entry generates an identity-related demand when it contains at least two prototypes and $h_k^{\mathrm{id}}>\tau_{\mathrm{id}}$. Once sufficient uncertainty history is available, we additionally require $|s_k|>\tau_{\mathrm{trend}}$, where $s_k$ is the slope of a line fitted to recent identity-uncertainty estimates. This suppresses repeated verification of entries whose identity uncertainty has stabilized. The uncertain-object demand set is $\mathcal{Y}^{o}=\mathcal{Y}^{\mathrm{exist}}\cup\mathcal{Y}^{\mathrm{id}}$.

Direct voxel-wise visibility evaluation is computationally expensive, whereas overly coarse aggregation may obscure the spatial extent of sensing demands. We therefore use principal component analysis (PCA) to recursively partition extended frontiers and visually unobserved surfaces into compact local units compatible with the camera FoV, while retaining sparse 3D support samples. Uncertain-object demands reuse the geometric support of their corresponding memory entries. Each demand is represented as $y_j=(\mathbf{p}_j,\mathcal{S}_j)$, where $\mathbf{p}_j$ is its spatial anchor and $\mathcal{S}_j$ contains sparse 3D support samples for visibility evaluation. This unified representation enables joint viewpoint selection across heterogeneous sensing demands.

\subsection{Joint Viewpoint Selection}
\label{sec:viewpoints}

Multiple sensing demands may be observable from the same camera pose. Generating a separate viewpoint for each demand would therefore introduce redundant observations and unnecessary motion. SMART instead jointly evaluates candidate viewpoints and selects a compact set that covers the current actionable demands (Fig.~\ref{fig:exploration-method}, upper row).

\subsubsection{Candidate viewpoint coverage evaluation}

Candidate navigation positions are sampled from the navigation graph $\mathcal{G}^{\mathrm{nav}}$ around demand anchors and their projected geometric support. Candidate yaw angles are enumerated at each retained position, forming a viewpoint set $\mathcal{B}=\{v_i\}_{i=1}^{N_b}$, where $v_i=(\mathbf{x}_i,\theta_i)$ specifies a candidate position and viewing direction. We construct a binary visibility matrix $\mathbf{A}\in\{0,1\}^{N_b\times|\mathcal{Y}|}$, where $A_{ij}=1$ indicates that viewpoint $v_i$ covers demand $y_j$.

Coverage is evaluated using the 3D support samples $\mathcal{S}_j$ rather than the demand anchor alone. A viewpoint covers a demand only if it is reachable and at least one support sample lies within the camera's sensing range and FoV with an unobstructed line of sight. Demands observable from at least one feasible candidate form the actionable subset
\begin{equation}
    \widetilde{\mathcal{Y}}
    =
    \left\{
    y_j\in\mathcal{Y}
    \;\middle|\;
    \sum_i A_{ij}>0
    \right\}.
    \label{eq:actionable-demands}
\end{equation}
Candidate viewpoints covering no actionable demands are discarded. The retained viewpoints and their visibility matrix over actionable demands are denoted by $\widetilde{\mathcal{B}}$ and $\widetilde{\mathbf{A}}$, respectively. Demands without feasible viewpoints remain unresolved in memory and may become actionable as exploration progresses.

\subsubsection{Cost-aware set-cover optimization}

To reduce redundant observations while accounting for travel and consistency between planning cycles, we formulate viewpoint selection as lexicographic set cover. Let $b_i\in\{0,1\}$ indicate whether $v_i\in\widetilde{\mathcal{B}}$ is selected. Its secondary cost $c_i$ combines a bounded, normalized displacement from the robot's current position with a preference for viewpoints near those selected in the previous cycle. The optimization is
\begin{equation}
\begin{aligned}
    \underset{\mathbf{b}}{\operatorname{lexmin}}\quad
    &\left(
    \sum_i b_i,\;
    \sum_i c_i b_i
    \right)\\
    \mathrm{s.t.}\quad
    &\sum_i \widetilde{A}_{ij}b_i\geq1,
    \quad \forall y_j\in\widetilde{\mathcal{Y}},\\
    &b_i\in\{0,1\}.
\end{aligned}
\label{eq:set-cover}
\end{equation}
We first minimize the number of selected viewpoints and then minimize their total cost under the resulting cardinality bound. We approximately solve both stages with time-limited CP-SAT optimization~\cite{ortools_cp_sat}.

The resulting viewpoint set is denoted by $\mathcal{B}^{\star}$, with selected indices $\mathcal{I}^{\star}$. Each actionable demand is assigned to a selected viewpoint that covers it, choosing the viewpoint closest to its anchor when multiple selected viewpoints provide coverage. Let $\phi(j)$ denote the selected viewpoint index assigned to demand $y_j$. The demands assigned to viewpoint $i$ form
\begin{equation}
    \mathcal{E}_i
    =
    \left\{
    y_j\in\widetilde{\mathcal{Y}}
    \mid \phi(j)=i
    \right\}.
    \label{eq:assigned-demands}
\end{equation}
Assigning demands to each selected viewpoint lets SMART replace it during refinement with an alternative that retains sufficient coverage.

\subsection{Region-Guided Observation Planning}
\label{sec:planning}

To efficiently address demands across the environment, the memory exploits its evolving region structure $\mathcal{V}^{r}$ to organize observations hierarchically (Fig.~\ref{fig:exploration-method}, lower row). Each selected viewpoint is assigned to a functional region based on its spatial location. Regions with selected viewpoints are active for the current acquisition cycle.

\subsubsection{Inter-region sequencing}

At the inter-region level, the memory orders active regions globally to establish a coherent long-horizon acquisition sequence. Let $\mathcal{R}\subseteq\mathcal{V}^{r}$ denote the active regions and $\mathcal{B}_a^{\star}$ the selected viewpoints assigned to region $a$.

We estimate inter-region transition costs from A* paths between selected viewpoints on the navigation graph $\mathcal{G}^{\mathrm{nav}}$. For regions $a$ and $b$, let
\begin{equation}
    \mathcal{C}_{ab}
    =
    \left\{
    d_{\mathrm{nav}}(\mathbf{x}_i,\mathbf{x}_j)
    \mid
    v_i\in\mathcal{B}_a^{\star},
    v_j\in\mathcal{B}_b^{\star}
    \right\}
    \label{eq:region-pair-costs}
\end{equation}
denote the finite path costs between their associated viewpoints. When $\mathcal{C}_{ab}$ is nonempty, the inter-region transition cost is $D^{R}_{ab}=P_{\rho}(\mathcal{C}_{ab})$, where $P_{\rho}$ denotes the empirical $\rho$-quantile. If no viewpoint pair is connected by a feasible path, the transition is infeasible. The start cost $D^{R}_{0,a}$ uses the same quantile of finite path costs from the robot's current position to the reachable selected viewpoints in region $a$.

Starting from the robot's current pose, represented by a virtual start node indexed by $0$, the global region sequence is determined by
\begin{equation}
    \pi_R^{\star}
    =
    \arg\min_{\pi\in\Pi(\mathcal{R})}
    \left(
    D^{R}_{0,\pi_1}
    +
    \sum_{k=1}^{|\mathcal{R}|-1}
    D^{R}_{\pi_k,\pi_{k+1}}
    \right),
    \label{eq:region-route}
\end{equation}
Here $\Pi(\mathcal{R})$ contains the candidate visiting sequences of active regions. We exclude infeasible transitions and solve the open-route asymmetric traveling-salesman problem using an LKH-based solver~\cite{helsgaun2000effective}.

The global route determines which functional region to attend to next and limits unnecessary transitions between regions, leaving the choice of individual observation poses to local refinement.

\subsubsection{Intra-region viewpoint refinement}

SMART refines the observation sequence for the first scheduled region $r^{\star}=\pi_{R,1}^{\star}$. Each selected viewpoint can be replaced by an alternative from the shared candidate pool that covers a sufficient fraction of its assigned demands.

Let $\mathcal{I}_{r^{\star}}^{\star}$ index the selected viewpoints in the current region with nonempty assigned demand sets $\mathcal{E}_i$, and let $N_L=|\mathcal{I}_{r^{\star}}^{\star}|$. Let $\mathcal{C}(v_l)$ denote the actionable demands observable from a retained candidate $v_l$. For each $i\in\mathcal{I}_{r^{\star}}^{\star}$, the admissible substitutes are
\begin{equation}
    \mathcal{Q}_i
    =
    \left\{
    v_l\in\widetilde{\mathcal{B}}
    \;\middle|\;
    \frac{
    |\mathcal{C}(v_l)\cap\mathcal{E}_i|
    }{
    |\mathcal{E}_i|
    }
    \geq\gamma
    \right\},
    \label{eq:coverage-replacements}
\end{equation}
where $\gamma\in(0,1]$ specifies the minimum retained fraction of the assigned demands. The region structure groups observation responsibilities, and a substitute may lie outside $r^{\star}$ if it satisfies the coverage constraint. Any unresolved demands are reconsidered after subsequent memory updates.

The memory jointly selects one representative viewpoint $u_i\in\mathcal{Q}_i$ from each group and optimizes their visiting order $\pi_L$ by minimizing
\begin{equation}
\begin{aligned}
    (\pi_L^{\star},\{u_i^{\star}\})
    =
    \arg\min_{\pi,\;u_i\in\mathcal{Q}_i}
    \Bigl[
    &\lambda_0 d(u_0,u_{\pi_1})\\
    &+\sum_{k=1}^{N_L-1}
    d(u_{\pi_k},u_{\pi_{k+1}})\\
    &+c_{\mathrm{T}}(u_{\pi_{N_L}})
    \Bigr],
\end{aligned}
\label{eq:local-route}
\end{equation}
where $u_0$ denotes the current robot pose and $d(u,v)=d_{\mathrm{nav}}(\mathbf{x}(u),\mathbf{x}(v))$ is the A* path cost between viewpoints on $\mathcal{G}^{\mathrm{nav}}$. The weight $\lambda_0\geq1$ emphasizes the initial transition to prioritize the next observation under closed-loop replanning.

The selected executable viewpoints in the next scheduled region form the terminal set $\mathcal{Q}_{\mathrm{T}}$. The terminal cost is defined as
\begin{equation}
    c_{\mathrm{T}}(u)
    =
    \begin{cases}
    \displaystyle
    \min_{v\in\mathcal{Q}_{\mathrm{T}}}d(u,v),
    &\mathcal{Q}_{\mathrm{T}}\neq\emptyset,\\
    0,
    &\text{otherwise}.
    \end{cases}
    \label{eq:terminal-cost}
\end{equation}
This look-ahead term encourages the local sequence to conclude near a favorable transition to the next region. The resulting generalized traveling-salesman problem is solved using the GLKH heuristic~\cite{helsgaun2015equality}.

Inter-region sequencing reduces unnecessary transitions between regions, while intra-region refinement allows viewpoints to be replaced with more efficient alternatives under coverage constraints.

\subsection{Closed-Loop Execution and Replanning}
\label{sec:execution}

The memory continuously refines itself through interaction with the environment (Fig.~\ref{fig:exploration-method}). In each planning cycle, SMART executes only the first viewpoint in the refined local sequence and continuously integrates incoming LiDAR and RGB-D observations into the geometric map and object--region memory. As the memory evolves, resolved demands disappear, newly revealed gaps can generate demands, and region assignments can change.

SMART replans when the current viewpoint is reached or invalidated. During execution, changes in geometric frontiers or unobserved surfaces trigger viewpoint updates, with the current goal retained whenever it remains valid. Each new observation planning cycle performs joint viewpoint selection and region-guided observation planning using the updated memory. Active acquisition pauses when no executable goal remains, while memory updates continue during downstream tasks.

For physical execution, SMART refines the viewing direction to maximize coverage of the assigned demands, then plans mobile-base motion~\cite{apexnav2026} and tracks the resulting trajectory~\cite{wu2026synergizing}.

\section{Scene Memory Experiments}
\label{sec:memory-results}

To isolate memory maintenance from active sensing, we first evaluated SMART under fixed, temporally ordered RGB-D observations from Replica~\cite{straub2019replica}, ScanNet~\cite{dai2017scannet}, and Matterport3D (MP3D)~\cite{chang2017matterport3d}. The evaluation examines object-memory fidelity, processing efficiency, and functional region organization. The fixed-observation benchmarks, frontend timing tests, and simulated exploration experiments (Sec.~\ref{sec:exploration}) ran on an Intel Core i5-13600KF CPU and an NVIDIA GeForce RTX 3090 Ti GPU. The fixed-observation and exploration benchmarks weight scenes equally.

\begin{figure*}[t]
    \centering
    \includegraphics[width=\textwidth]{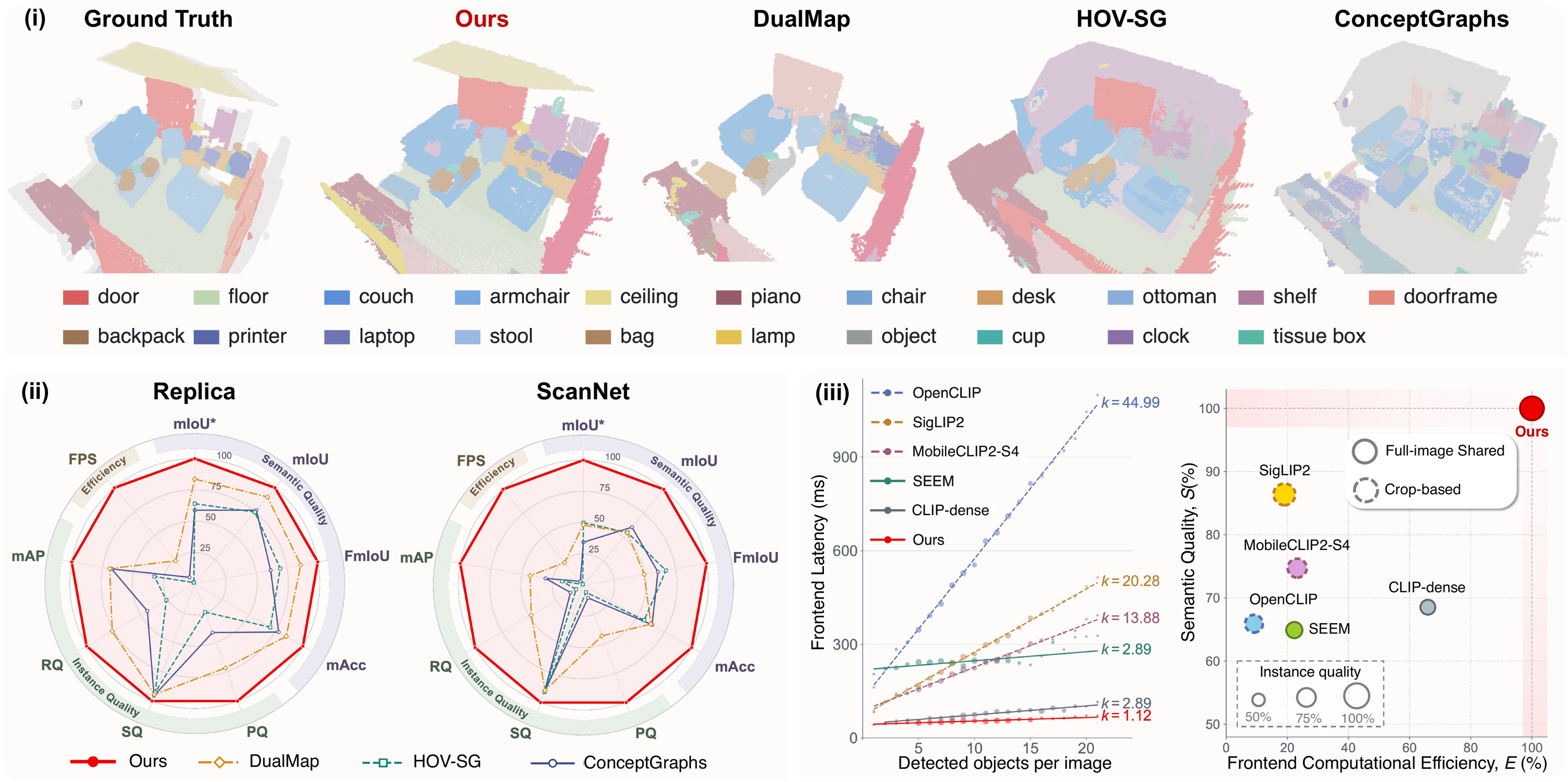}
    \caption{
        \textbf{Object-memory quality and frontend efficiency.}
        (i) Qualitative comparison in ScanNet scene \texttt{0050\_00}. (ii) Memory quality and throughput normalized to the best method per metric and dataset. (iii) Frontend latency versus object count (left) and semantic quality versus frontend efficiency (right). In the right plot, bubble area represents instance quality and all three scores are normalized to SMART.
    }
    \label{fig:object-memory-results}
\end{figure*}

\subsection{Object Memory Evaluation Setup}
\label{sec:object-results}

\begin{table*}[t]
    \centering
    \caption{Object-memory quality and throughput.}
    \label{tab:s-object-benchmark}

    \setexperimenttable
    \setlength{\tabcolsep}{2pt}

    \makebox[\textwidth][c]{%
    \begin{tabular}{@{}llccccccccc@{}}
        \toprule
        \textbf{Dataset}
        & \textbf{Method}
        & \textbf{mIoU$^{\ast}$} $\uparrow$
        & \textbf{PQ} $\uparrow$
        & \textbf{SQ} $\uparrow$
        & \textbf{RQ} $\uparrow$
        & \textbf{mAP} $\uparrow$
        & \textbf{mIoU} $\uparrow$
        & \textbf{F-mIoU} $\uparrow$
        & \textbf{mAcc} $\uparrow$
        & \textbf{FPS} $\uparrow$ \\
        \midrule
        \multirow{4}{*}{Replica}
        & ConceptGraphs~\cite{conceptgraphs2023} & 0.1788 & 0.1508 & 0.7618 & 0.1986 & 0.1879 & 0.3126 & 0.3964 & 0.3927 & 0.5695 \\

        & HOV-SG~\cite{hovsg2024} & 0.1948 & 0.0877 & 0.7394 & 0.1191 & 0.0912 & 0.3047 & 0.4465 & 0.3537 & $<0.1$ \\

        & DualMap~\cite{dualmap2025} & 0.2549 & 0.2598 & 0.7539 & 0.3458 & 0.1923 & 0.3691 & 0.5535 & 0.4281 & 2.0582 \\

        & \textbf{SMART} & \textbf{0.3047} & \textbf{0.3617} & \textbf{0.7989} & \textbf{0.4533} & \textbf{0.2783} & \textbf{0.4077} & \textbf{0.6426} & \textbf{0.5064} & \textbf{8.6445} \\
        \midrule
        \multirow{4}{*}{ScanNet}
        & ConceptGraphs~\cite{conceptgraphs2023} & 0.0996 & 0.0343 & 0.7334 & 0.0463 & 0.1025 & 0.2892 & 0.3511 & 0.3632 & 0.4653 \\

        & HOV-SG~\cite{hovsg2024} & 0.1449 & 0.0192 & 0.7325 & 0.0262 & 0.0574 & 0.2627 & 0.3886 & 0.3217 & $<0.1$ \\

        & DualMap~\cite{dualmap2025} & 0.1399 & 0.1358 & 0.7217 & 0.1874 & 0.1443 & 0.2618 & 0.2864 & 0.3573 & 2.8235 \\

        & \textbf{SMART} & \textbf{0.2906} & \textbf{0.3139} & \textbf{0.8055} & \textbf{0.3894} & \textbf{0.3333} & \textbf{0.4784} & \textbf{0.5798} & \textbf{0.5727} & \textbf{12.0432} \\
        \bottomrule
    \end{tabular}%
    }
\end{table*}

Following HOV-SG~\cite{hovsg2024}, we evaluate object memory on eight Replica scenes (office0--office4 and room0--room2) and five ScanNet scenes (scene0011\_00, scene0050\_00, scene0231\_00, scene0378\_00, and scene0518\_00). All methods process RGB-D frames in temporal order with stride 10. ConceptGraphs~\cite{conceptgraphs2023}, HOV-SG~\cite{hovsg2024}, and DualMap~\cite{dualmap2025} serve as baselines under the same semantic and instance evaluation protocol.

SMART uses YOLOE-11L-PF for instance segmentation and SigLIP2 So400m/16 NaFlex with 768 image patches for feature extraction. Association uses $\tau_g=0.20$, $\tau_a=0.50$, $\lambda_g=0.30$, and $\lambda_a=0.70$. The prototype bank retains up to eight descriptors with $\tau_{\mathrm{proto}}=0.90$. Fragment merging uses $N_{\min}^{\mathrm{vox}}=15$, $\tau_{\mathrm{vox}}=0.25$, $\tau_{\mathrm{merge}}=0.55$, and an association-ambiguity count threshold of 2. Lifecycle parameters $(L_{\mathrm{prior}},\Delta L_{\mathrm{hit}},\Delta L_{\mathrm{miss}},\tau_{\mathrm{remove}})$ are $(-1.1,1.0,-0.2,0.08)$ for Replica and $(-2.1,0.7,-0.5,0.10)$ for ScanNet, reflecting their different observation characteristics. Both use $\tau_{\mathrm{exist}}=0.82$. We also use the ScanNet lifecycle settings in simulated exploration and real-world deployment.

\begin{table*}[t]
    \centering
    \caption{Frontend encoding comparison.}
    \label{tab:s-frontends}

    \setexperimenttable
    \setlength{\tabcolsep}{2pt}

    \makebox[\textwidth][c]{%
    \begin{tabular}{@{}lllccccccc@{}}
        \toprule
        \textbf{Dataset}
        & \textbf{Encoding}
        & \textbf{Method}
        & \textbf{mIoU$^{\ast}$} $\uparrow$
        & \textbf{PQ} $\uparrow$
        & \textbf{mAP} $\uparrow$
        & \textbf{mIoU} $\uparrow$
        & \textbf{F-mIoU} $\uparrow$
        & \textbf{mAcc} $\uparrow$
        & \textbf{TPF (s)} $\downarrow$ \\
        \midrule
        \multirow[c]{6}{*}{Replica}
        & \multirow[c]{3}{*}{\textit{Crop-based}} & OpenCLIP~\cite{openclip2023} & 0.2080 & 0.2627 & 0.2070 & 0.3073 & 0.4631 & 0.3679 & 0.6223 \\

        &  & MobileCLIP2-S4~\cite{faghri2025mobileclip2} & 0.2400 & 0.2850 & 0.2300 & 0.3459 & 0.5457 & 0.4228 & 0.2362 \\

        &  & SigLIP2~\cite{siglip2} & 0.2489 & 0.3294 & 0.2121 & 0.3345 & 0.5474 & 0.4225 & 0.2915 \\
        \cmidrule(lr){2-10}
        & \multirow[c]{3}{*}{\makecell{\textit{Full-image}\\\textit{shared}}} & SEEM~\cite{seem2023,openfusion2024} & 0.2375 & 0.3108 & 0.1894 & 0.3137 & 0.5617 & 0.3609 & 0.1960 \\

        &  & CLIP-dense~\cite{findanything2025} & 0.2486 & 0.2709 & 0.1567 & 0.3333 & 0.5336 & 0.4069 & 0.0744 \\

        &  & \textbf{SMART} & \textbf{0.3047} & \textbf{0.3617} & \textbf{0.2783} & \textbf{0.4077} & \textbf{0.6426} & \textbf{0.5064} & \textbf{0.0515} \\
        \midrule
        \multirow[c]{6}{*}{ScanNet}
        & \multirow[c]{3}{*}{\textit{Crop-based}} & OpenCLIP~\cite{openclip2023} & 0.1597 & 0.2192 & 0.2036 & 0.2732 & 0.3817 & 0.3501 & 0.5807 \\

        &  & MobileCLIP2-S4~\cite{faghri2025mobileclip2} & 0.1723 & 0.2194 & 0.2281 & 0.3241 & 0.4212 & 0.3781 & 0.2343 \\

        &  & SigLIP2~\cite{siglip2} & 0.2615 & 0.3061 & 0.2921 & 0.4192 & 0.5472 & 0.4967 & 0.2826 \\
        \cmidrule(lr){2-10}
        & \multirow[c]{3}{*}{\makecell{\textit{Full-image}\\\textit{shared}}} & SEEM~\cite{seem2023,openfusion2024} & 0.1361 & 0.1958 & 0.1233 & 0.2259 & 0.3597 & 0.2841 & 0.2946 \\

        &  & CLIP-dense~\cite{findanything2025} & 0.1546 & 0.1627 & 0.1742 & 0.2875 & 0.2658 & 0.3571 & 0.0913 \\

        &  & \textbf{SMART} & \textbf{0.2906} & \textbf{0.3139} & \textbf{0.3333} & \textbf{0.4784} & \textbf{0.5798} & \textbf{0.5727} & \textbf{0.0578} \\
        \bottomrule
    \end{tabular}%
    }
\end{table*}

\begin{table}[t]
    \centering
    \caption{
        Object-memory consolidation ablation.
    }
    \label{tab:s-object-ablation}

    \setexperimenttable
    \setlength{\tabcolsep}{3pt}

    \begin{tabular}{@{}llccc@{}}
        \toprule
        \textbf{Dataset}
        & \textbf{Method}
        & \textbf{PQ} $\uparrow$
        & \textbf{SQ} $\uparrow$
        & \textbf{RQ} $\uparrow$ \\
        \midrule

        \multirow{4}{*}{Replica}
        & w/o Both
        & 0.1574
        & 0.7312
        & 0.2130 \\

        & w/o Fragment Merging
        & 0.2173
        & 0.7506
        & 0.2884 \\

        & w/o Lifecycle Management
        & 0.3490
        & \textbf{0.8019}
        & 0.4343 \\

        & \textbf{SMART}
        & \textbf{0.3617}
        & 0.7989
        & \textbf{0.4533} \\

        \midrule

        \multirow{4}{*}{ScanNet}
        & w/o Both
        & 0.0786
        & 0.7240
        & 0.1084 \\

        & w/o Fragment Merging
        & 0.2216
        & 0.7464
        & 0.2945 \\

        & w/o Lifecycle Management
        & 0.1778
        & 0.7946
        & 0.2232 \\

        & \textbf{SMART}
        & \textbf{0.3139}
        & \textbf{0.8055}
        & \textbf{0.3894} \\

        \bottomrule
    \end{tabular}
\end{table}

We report mIoU$^{\ast}$, mIoU, frequency-weighted mIoU (F-mIoU), and mean class accuracy (mAcc). We exclude invalid or ignored ground-truth points. Predictions of ignored categories at valid points contribute zero IoU to mIoU$^{\ast}$.

Let $IoU_c$ denote the point-based IoU for class $c$, and let $\mathcal{C}_{\mathrm{gt}}$ and $\mathcal{C}_{\mathrm{pred}}$ denote the ground-truth and predicted class sets. We compute
\begin{equation}
\begin{aligned}
\mathrm{mIoU}&=\frac{\sum_{c\in\mathcal{C}_{\mathrm{gt}}}IoU_c}{|\mathcal{C}_{\mathrm{gt}}|},\\
\mathrm{mIoU}^{\ast}&=\frac{\sum_{c\in\mathcal{C}_{\mathrm{gt}}\cup\mathcal{C}_{\mathrm{pred}}}IoU_c}{|\mathcal{C}_{\mathrm{gt}}\cup\mathcal{C}_{\mathrm{pred}}|}.
\end{aligned}
\label{eq:s-semantic-metrics}
\end{equation}
F-mIoU weights class IoUs by ground-truth point frequency, and mAcc averages per-class accuracy.

For instance evaluation, we assign predicted instance IDs to ground-truth evaluation points by KNN voting. Following Kirillov et al.~\cite{kirillov2019panoptic}, we match same-class instances one-to-one at point-based IoU above 0.5. Let $\mathcal{M}$ denote the matched pairs, and let $TP$, $FP$, and $FN$ count matches, unmatched valid predictions, and unmatched ground-truth instances, respectively. We compute segmentation quality (SQ), recognition quality (RQ), and panoptic quality (PQ) as
\begin{equation}
\begin{aligned}
SQ&=\frac{1}{TP}\sum_{(p,g)\in\mathcal{M}}IoU(p,g),\\
RQ&=\frac{TP}{TP+\tfrac12 FP+\tfrac12 FN},\qquad PQ=SQ\,RQ.
\end{aligned}
\label{eq:s-panoptic-metrics}
\end{equation}
We set scores with zero denominators to zero and average each metric independently across scenes. We compute mean average precision (mAP) using confidence-ranked, same-class one-to-one matching and interpolated precision--recall AP over valid ground-truth classes and IoU thresholds from 0.50 to 0.95 in steps of 0.05. We compute the mean processing time per frame for each scene, average these times equally across scenes, and report the reciprocal as complete-pipeline throughput (FPS). Processing time includes frontend processing, 3D projection, memory updates, and online postprocessing.

\subsection{Object Memory Benchmark}

SMART achieves the highest scores across all semantic and instance-level metrics on Replica and ScanNet (Fig.~\ref{fig:object-memory-results}(ii) and Table~\ref{tab:s-object-benchmark}). Relative to the strongest baseline for each metric, SMART improves mIoU$^{\ast}$, PQ, and mAP by 19.5\%, 39.2\%, and 44.7\% on Replica and by 100.6\%, 131.1\%, and 131.0\% on ScanNet, respectively. On both datasets, the gains in RQ substantially exceed those in SQ, indicating larger improvements in instance recovery than in geometric overlap among matched instances.

The relative gains are larger on ScanNet, whose real RGB-D sequences contain noisier and less complete depth, heavier occlusion, and stronger cross-view appearance variation than Replica's synthetic sequences. In the ScanNet example in Fig.~\ref{fig:object-memory-results}(i), SMART recovers more complete object geometry, produces fewer fragmented instances, and more closely matches the ground-truth semantics.

The complete pipeline runs at 8.64 FPS on Replica and 12.04 FPS on ScanNet, reaching 4.2$\times$ and 4.3$\times$ the throughput of DualMap, the fastest baseline, respectively. These results demonstrate that improved memory fidelity can be achieved alongside substantially higher processing efficiency, supporting continuous online memory maintenance.

\begin{figure}[t]
    \centering
    \includegraphics[width=\columnwidth]{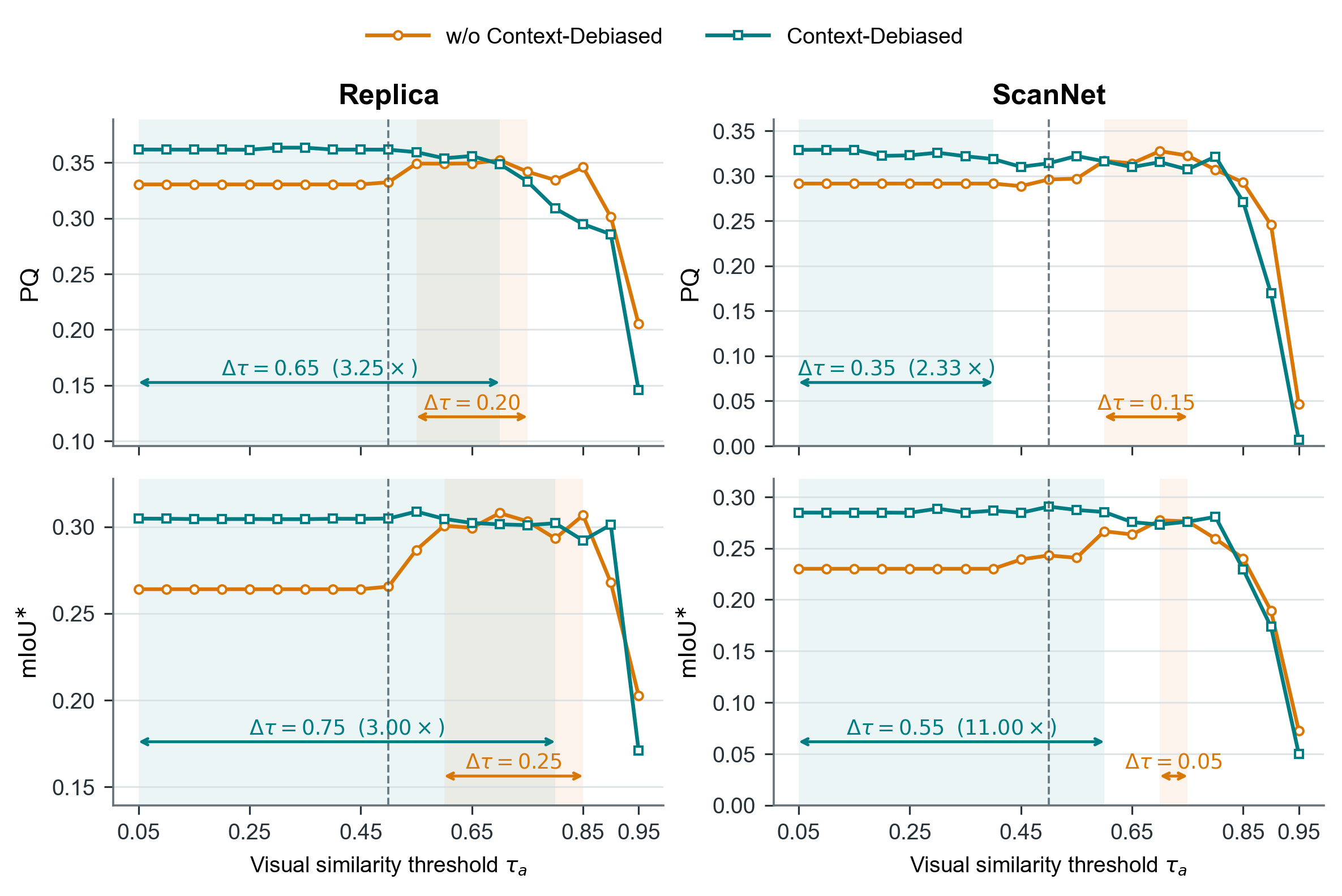}
    \caption{
        \textbf{Effect of context debiasing on association robustness.}
        Shading and arrows mark the longest contiguous threshold intervals retaining at least 95\% of each configuration's peak performance. Vertical dashed lines mark $\tau_a=0.50$.
    }
    \label{fig:s-association}
\end{figure}

\begin{figure*}[t]
    \centering
    \includegraphics[width=\textwidth]{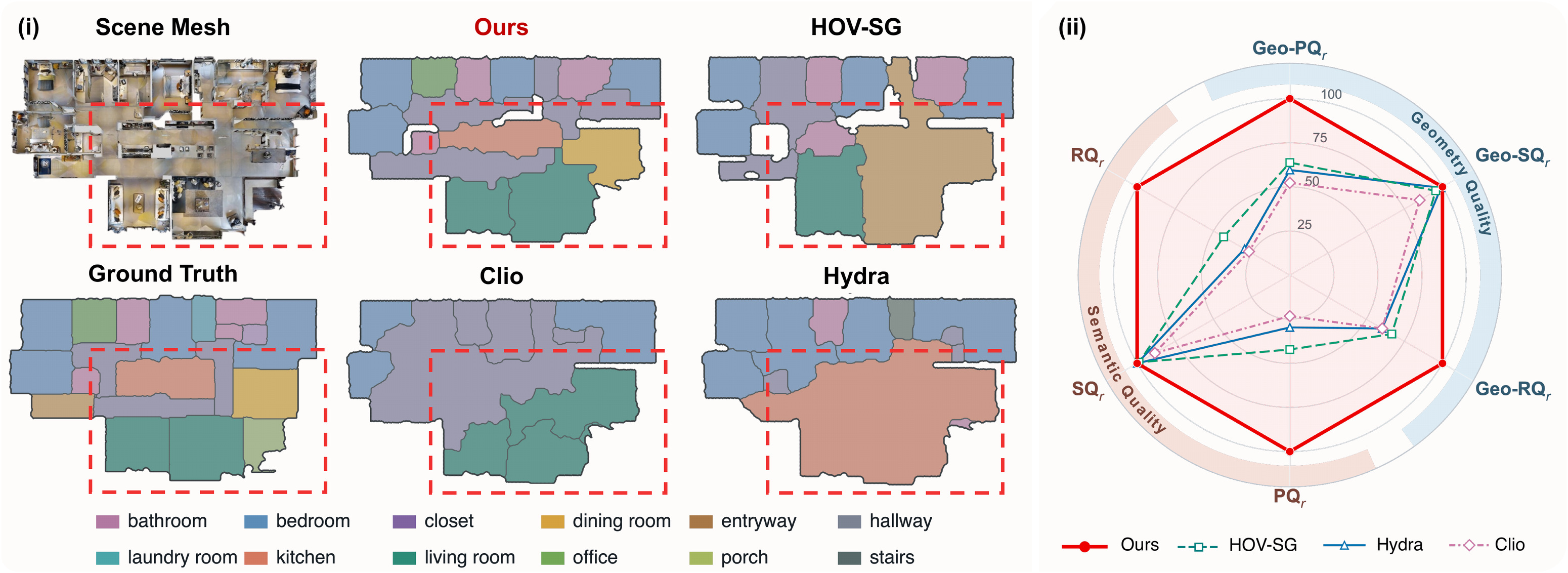}
    \caption{
        \textbf{Functional region memory benchmark.}
        (i) Region partitions in MP3D scene \texttt{zsNo4HB9uLZ}. Dashed boxes highlight the open-plan area. (ii) Geometry-only and geometry-plus-semantics metrics normalized to the best method per metric.
    }
    \label{fig:region-memory-results}
\end{figure*}

\begin{table*}[t]
    \centering
    \caption{Region-memory quality and footprint coverage.}
    \label{tab:s-region-benchmark}

    \setexperimenttable
    \setlength{\tabcolsep}{2.5pt}

    \makebox[\textwidth][c]{%
    \begin{tabular}{@{}lccccccccc@{}}
        \toprule
        \multirow{2}{*}{\textbf{Method}}
        & \multicolumn{3}{c}{\textit{Geometry}}
        & \multicolumn{3}{c}{\textit{Geometry + Semantics}}
        & \multicolumn{3}{c}{\textit{Footprint Coverage}} \\
        \cmidrule(lr){2-4}
        \cmidrule(lr){5-7}
        \cmidrule(lr){8-10}
        & $\mathbf{Geo\mbox{-}PQ}_{r}$ $\uparrow$
        & $\mathbf{Geo\mbox{-}SQ}_{r}$ $\uparrow$
        & $\mathbf{Geo\mbox{-}RQ}_{r}$ $\uparrow$
        & $\mathbf{PQ}_{r}$ $\uparrow$
        & $\mathbf{SQ}_{r}$ $\uparrow$
        & $\mathbf{RQ}_{r}$ $\uparrow$
        & \textbf{F1} $\uparrow$
        & \textbf{Prec.} $\uparrow$
        & \textbf{Recall} $\uparrow$ \\
        \midrule
        Hydra~\cite{hydra2022}
        & 0.341 & 0.765 & 0.447 & 0.152 & 0.771 & 0.197 & 0.817 & 0.742 & \textbf{0.911} \\
        HOV-SG~\cite{hovsg2024}
        & 0.365 & 0.739 & 0.494 & 0.217 & 0.763 & 0.287 & 0.767 & 0.726 & 0.819 \\
        Clio~\cite{clio2024}
        & 0.300 & 0.657 & 0.448 & 0.119 & 0.683 & 0.177 & 0.762 & 0.704 & 0.836 \\
        \textbf{SMART}
        & \textbf{0.573} & \textbf{0.773} & \textbf{0.739}
        & \textbf{0.514} & \textbf{0.772} & \textbf{0.662}
        & \textbf{0.858} & \textbf{0.881} & 0.836 \\
        \bottomrule
    \end{tabular}%
    }
\end{table*}

\subsection{Object Memory Component Analysis}

\subsubsection{Instance Encoding}

We next evaluate whether instance-level semantics can be extracted more efficiently without sacrificing discrimination, keeping the downstream memory pipeline unchanged. The compared frontends include crop-based OpenCLIP~\cite{openclip2023}, MobileCLIP2-S4~\cite{faghri2025mobileclip2}, and SigLIP2~\cite{siglip2}, and shared-image SEEM~\cite{seem2023,openfusion2024} and CLIP-dense~\cite{findanything2025}. CLIP-dense uses the official FindAnything dense vision encoder with YOLOE-11L-PF masks in place of the original mask proposals. All frontends use GPU-accelerated inference, with batched crop encoding for crop-based methods. Table~\ref{tab:s-frontends} reports mean frontend time per frame (TPF), including mask proposal generation and feature computation. The timing excludes model loading, visualization, 3D projection, and memory updates. After warm-up, latency is measured on the same 400 frames (200 per dataset), while memory quality is evaluated over the complete fixed sequences.

The latency profiles in Fig.~\ref{fig:object-memory-results}(iii) show that SMART achieves the lowest mean frontend latency ($54.7~\mathrm{ms}$), with a fitted increase of only $1.12~\mathrm{ms}$ per additional object over frames containing 1--21 detections. Relative to the fastest baseline, CLIP-dense ($82.9~\mathrm{ms}$ mean latency and $2.89~\mathrm{ms}$ per additional object), SMART reduces mean latency by 34.0\% with flatter per-object scaling.

To summarize the quality--efficiency comparison, we normalize each semantic metric (mIoU$^{\ast}$, mIoU, F-mIoU, and mAcc) and instance metric (PQ and mAP) by SMART's corresponding value and average the ratios equally across metrics and datasets. Frontend efficiency is $100\bar{t}_{\mathrm{SMART}}/\bar{t}_m$, where $\bar{t}_m$ is the mean latency of method $m$ over the paired timing frames. SigLIP2 achieves the highest baseline composite semantic and instance quality scores (86.4 and 88.1), but only 19.0\% of SMART's frontend speed. CLIP-dense achieves 66.0\% of SMART's speed, with quality scores of 68.5 and 58.8. With the SigLIP2 backbone held fixed, our shared full-image encoding and attentive readout improve the reported quality metrics by up to 31.2\% across both datasets while reducing frontend latency by approximately 80\% (Table~\ref{tab:s-frontends}). These results demonstrate that selective readout of shared image features improves both processing efficiency and instance-level discrimination.

\subsubsection{Context Debiasing}

We sweep the appearance-association threshold $\tau_a$ from 0.05 to 0.95 in increments of 0.05, with and without context debiasing, while holding all other components fixed. We measure threshold robustness by the longest contiguous interval over which each configuration retains at least 95\% of its peak performance. As shown in Fig.~\ref{fig:s-association}, context debiasing substantially widens these intervals. The PQ intervals expand by 3.25$\times$ and 2.33$\times$ on Replica and ScanNet, respectively, while the corresponding mIoU$^{\ast}$ intervals expand by 3.00$\times$ and 11.00$\times$. At the shared operating threshold $\tau_a=0.50$, debiasing improves PQ by 8.8\% and 6.1\%, and mIoU$^{\ast}$ by 14.8\% and 19.6\%, respectively. With context debiasing, all four dataset--metric combinations retain at least 95\% of their respective peak performance at this threshold, demonstrating improved association quality and reduced sensitivity to appearance-threshold selection.

\begin{figure*}[t]
    \centering
    \includegraphics[width=\textwidth]{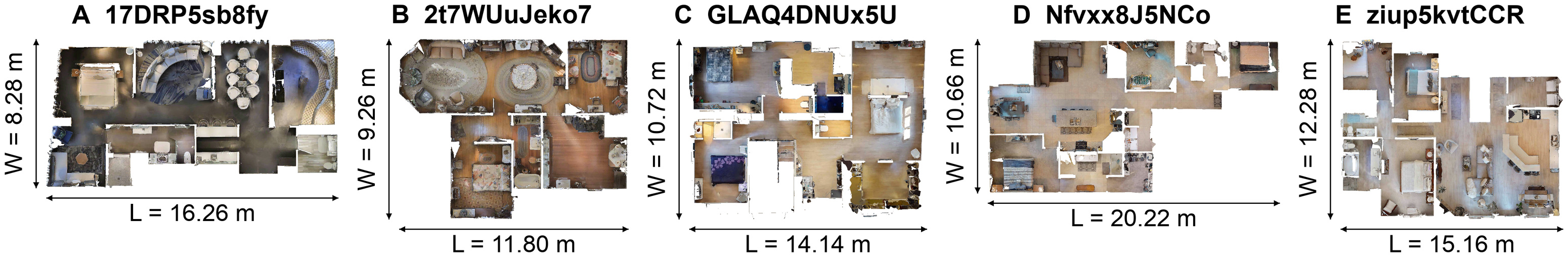}
    \caption{
        \textbf{Closed-loop exploration environments.}
        Top-down views of five of the seven evaluation scenes, including two from MP3D (A and B) and three from HM3D (C--E). The remaining two MP3D scenes are shown in Fig.~\ref{fig:exploration-results}.
    }
    \label{fig:s-exploration-scenes}
\end{figure*}

\begin{figure*}[t]
    \centering
    \includegraphics[width=0.97\textwidth]{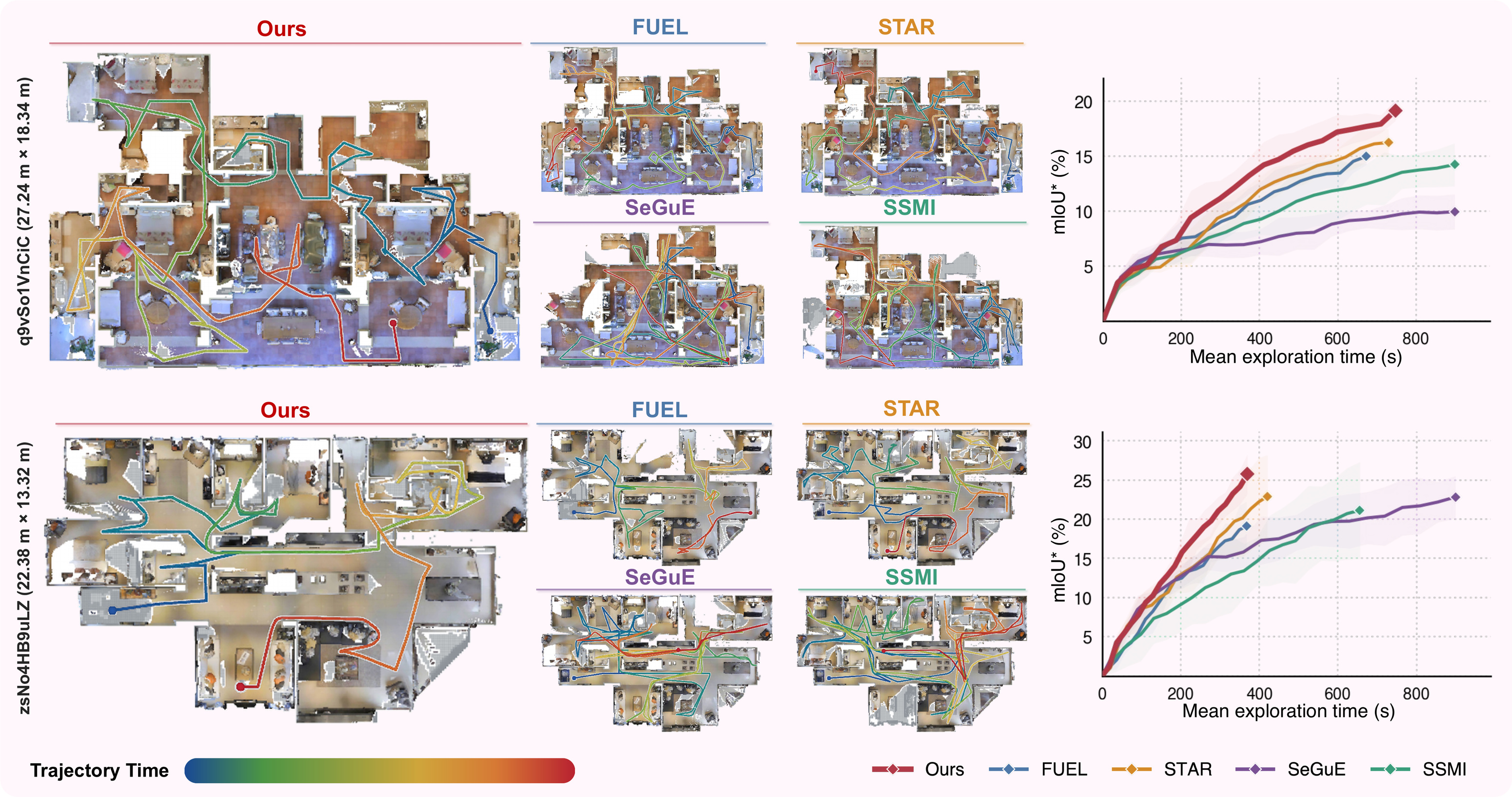}
    \caption{
        \textbf{Memory-quality evolution during closed-loop exploration.}
        Representative trajectories and mean mIoU$^{\ast}$ in two MP3D scenes. Five runs per method and scene are aligned by relative exploration progress and plotted against mean elapsed time. Shaded bands indicate pointwise 95\% Student's $t$ confidence intervals.
    }
    \label{fig:exploration-results}
\end{figure*}

\subsubsection{Fragment Merging and Lifecycle Management}

We separately disable fragment merging, lifecycle management, and both components, keeping the frontend, association procedure, observations, and evaluator unchanged (Table~\ref{tab:s-object-ablation}). Removing fragment merging reduces RQ by 36.4\% on Replica and 24.4\% on ScanNet, whereas removing lifecycle management reduces RQ by 4.2\% and 42.7\%, respectively. Removing both causes larger RQ reductions of 53.0\% and 72.2\%. In contrast, SQ varies considerably less, indicating that the principal benefit is recovering and maintaining the correct set of object instances rather than merely improving the geometry of matched objects. These complementary effects explain why both fragment consolidation and evidence-based lifecycle management are needed, particularly under the noisy and incomplete observations of ScanNet.

\begin{table}[t]
    \centering
    \caption{
        Region-memory ablation.
    }
    \label{tab:s-region-ablation}

    \setexperimenttable
    \setlength{\tabcolsep}{2.5pt}
    \begin{tabular}{@{}lcccccc@{}}
        \toprule
        \multirow{2}{*}{\textbf{Variant}}
        & \multicolumn{3}{c}{\textit{Geo.}}
        & \multicolumn{3}{c}{\textit{Geo. + Sem.}} \\
        \cmidrule(lr){2-4}
        \cmidrule(lr){5-7}
        & \textbf{PQ}
        & \textbf{SQ}
        & \textbf{RQ}
        & \textbf{PQ}
        & \textbf{SQ}
        & \textbf{RQ} \\
        \midrule
        \multicolumn{7}{l}{\textit{Semantic Fusion}} \\
        w/o View Filtering
        & 0.556 & 0.784 & 0.708 & 0.501 & \textbf{0.782} & 0.638 \\
        Uniform Fusion
        & 0.545 & 0.756 & 0.722 & 0.501 & 0.758 & 0.661 \\
        \midrule
        \multicolumn{7}{l}{\textit{Region Partitioning}} \\
        Top-1
        & 0.454 & 0.737 & 0.616 & 0.416 & 0.745 & 0.559 \\
        AIB~\cite{clio2024}
        & 0.398 & \textbf{0.791} & 0.502 & 0.357 & 0.776 & 0.455 \\
        \midrule
        \textbf{SMART}
        & \textbf{0.573} & 0.773 & \textbf{0.739}
        & \textbf{0.514} & 0.772 & \textbf{0.662} \\
        \bottomrule
    \end{tabular}
\end{table}

\begin{table*}[t]
    \centering
    \caption{
        Memory-driven exploration benchmark.
    }
    \label{tab:s-exploration-benchmark}

    \setexperimenttable
    \begin{tabular}{@{}lcccccccc@{}}
        \toprule
        \textbf{Method}
        & \textbf{mIoU$^{\ast}$} $\uparrow$
        & \textbf{PQ} $\uparrow$
        & \textbf{SQ} $\uparrow$
        & \textbf{RQ} $\uparrow$
        & \textbf{mAP} $\uparrow$
        & \textbf{Time (s)} $\downarrow$
        & \textbf{Path (m)} $\downarrow$
        & \textbf{Timeouts (runs)} $\downarrow$\\
        \midrule

        FUEL~\cite{fuel2021}
        & 0.2055
        & 0.1389
        & 0.7355
        & 0.1891
        & 0.1019
        & \textbf{298.8}
        & \underline{95.5}
        & \textbf{0/35}\\

        STAR-Searcher~\cite{starsearcher2024}
        & \underline{0.2225}
        & 0.1594
        & 0.7329
        & \underline{0.2176}
        & 0.1226
        & 322.7
        & 102.8
        & \textbf{0/35}\\

        SeGuE~\cite{segue2025}
        & 0.2098
        & 0.1497
        & \underline{0.7448}
        & 0.2000
        & 0.1104
        & 853.2
        & 294.4
        & 33/35\\

        SSMI~\cite{ssmi2023}
        & 0.2223
        & \underline{0.1600}
        & \textbf{0.7548}
        & 0.2117
        & \underline{0.1332}
        & 582.1
        & 187.0
        & 12/35\\

        \textbf{SMART}
        & \textbf{0.2526}
        & \textbf{0.1744}
        & 0.7405
        & \textbf{0.2358}
        & \textbf{0.1582}
        & \underline{303.4}
        & \textbf{84.3}
        & \textbf{0/35}\\

        \bottomrule
    \end{tabular}
\end{table*}

\subsection{Region Memory Evaluation Setup}

We evaluate region memory on six conventional and open-plan MP3D scenes (17DRP5sb8fy, 8WUmhLawc2A, JeFG25nYj2p, RPmz2sHmrrY, q9vSo1VnCiC, and zsNo4HB9uLZ) against Hydra~\cite{hydra2022}, HOV-SG~\cite{hovsg2024}, and Clio~\cite{clio2024}. All methods use identical ordered RGB-D observations. SMART constructs its geometric map and free-space topology from depth alone. Region partitioning uses $\tau_H=0.60$, $\tau_w=0.40~\mathrm{m}$, $\tau_s=0.65$, and $\alpha=1.0$.

We evaluate region footprints on a common ground plane using a vocabulary of 21 functional categories, encoded verbatim with the SigLIP2 text encoder and L2-normalized.

Region-instance quality uses the PQ, SQ, and RQ formulations in Eq.~\eqref{eq:s-panoptic-metrics}, with one-to-one matching at 2D footprint IoU above 0.5. The geometry-only metrics ($\mathrm{Geo\mbox{-}PQ}_r$, $\mathrm{Geo\mbox{-}SQ}_r$, and $\mathrm{Geo\mbox{-}RQ}_r$) match by footprint IoU. The corresponding semantic metrics ($\mathrm{PQ}_r$, $\mathrm{SQ}_r$, and $\mathrm{RQ}_r$) also require matching functional labels. We adapt Hydra's bidirectional maximum-overlap evaluation~\cite{hydra2022}. Footprint precision averages each predicted region's maximum overlap fraction with any ground-truth region, weighted by predicted footprint area. Recall exchanges the two sets, and footprint F1 is their harmonic mean.

\begin{figure}[t]
    \centering
    \includegraphics[width=\columnwidth]{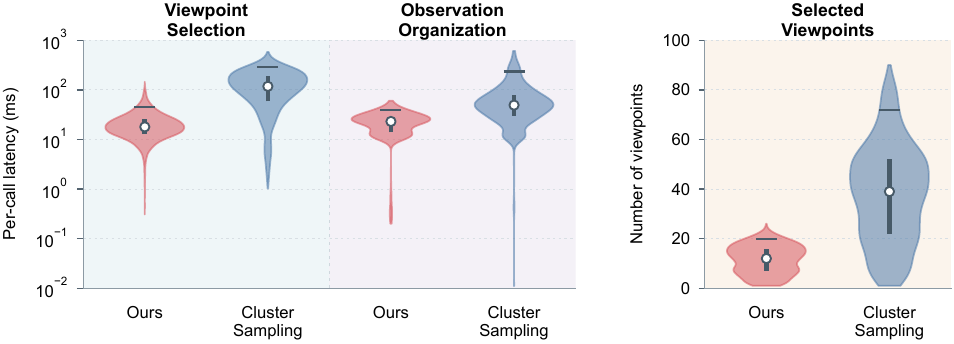}
    \caption{
        \textbf{Computational efficiency of joint viewpoint selection.}
        Per-call viewpoint-selection and observation-organization latencies, together with selected-viewpoint counts, for SMART and Clustered Views (labeled Cluster Sampling) across 20 runs in two MP3D scenes. White dots and dark bars indicate medians and interquartile ranges.
    }
    \label{fig:s-exploration-compute}
\end{figure}

\subsection{Region Memory Benchmark}
\label{sec:region-results}

SMART achieves the highest region PQ under both geometry-only and geometry-plus-semantics evaluation (Fig.~\ref{fig:region-memory-results}(ii) and Table~\ref{tab:s-region-benchmark}). Compared with HOV-SG, which has the highest baseline PQ in both settings, SMART improves $\mathrm{Geo\mbox{-}PQ}_r$ and $\mathrm{PQ}_r$ by 57.0\% and 136.9\%, respectively. The corresponding gains in $\mathrm{Geo\mbox{-}RQ}_r$ and $\mathrm{RQ}_r$ are 49.6\% and 130.7\%, while SMART achieves marginal improvements in SQ over the best baseline in each setting. The substantial gains in both recognition metrics indicate that SMART more accurately recovers distinct regions and identifies their functional semantics.

In open-plan spaces, functional boundaries do not necessarily coincide with walls or doorways. Figure~\ref{fig:region-memory-results}(i) shows how baselines merge adjacent functional areas, while SMART distinguishes the kitchen, living room, and hallway in closer agreement with the ground truth.

Conventional footprint-based precision, recall, and F1 scores have limited ability to evaluate region-instance quality. As these metrics neither enforce one-to-one region correspondence nor account for functional semantics, they can assign high scores to overmerged partitions that fail to distinguish individual functional regions. For instance, Hydra achieves the highest recall (0.911) and a relatively high F1 score (0.817), despite substantially lower $\mathrm{Geo\mbox{-}RQ}_r$ (0.447) and $\mathrm{RQ}_r$ (0.197). SMART achieves the highest precision (0.881) and F1 score (0.858), while maintaining a recall of 0.836. This discrepancy demonstrates that footprint coverage alone is insufficient for evaluating region-memory quality, motivating the use of PQ-based metrics as primary measures of geometric and semantic region-instance recovery.

\subsection{Region Memory Component Analysis}

We assess view filtering, reliability-weighted fusion, and distribution-aware partitioning while keeping the observations, topology, region vocabulary, and evaluator unchanged (Table~\ref{tab:s-region-ablation}). Removing view filtering or replacing reliability-weighted fusion with uniform fusion each reduces $\mathrm{PQ}_r$ by 2.5\%. Without view filtering, $\mathrm{RQ}_r$ and $\mathrm{Geo\mbox{-}RQ}_r$ decrease by 3.6\% and 4.2\%, respectively. Uniform fusion reduces $\mathrm{SQ}_r$ by 1.8\% with little change in region recognition. Replacing distribution-aware partitioning with Top-1 labels or topology-constrained Agglomerative Information Bottleneck (AIB) clustering~\cite{clio2024} reduces $\mathrm{PQ}_r$ by 19.1\% and 30.5\%, respectively. AIB retains relatively strong geometric overlap but substantially degrades region recognition. These results demonstrate the importance of reliable multi-view semantics and distribution-aware partitioning for recovering distinct functional regions rather than merely refining their boundaries.
\par

\section{Memory-Driven Exploration Experiments}
\label{sec:exploration}

Having validated memory maintenance under fixed observations, we next evaluate whether SMART can actively resolve its own deficits and improve memory completeness with efficient sensing and motion.

\begin{figure*}[t]
    \centering
    \includegraphics[width=0.90\textwidth]{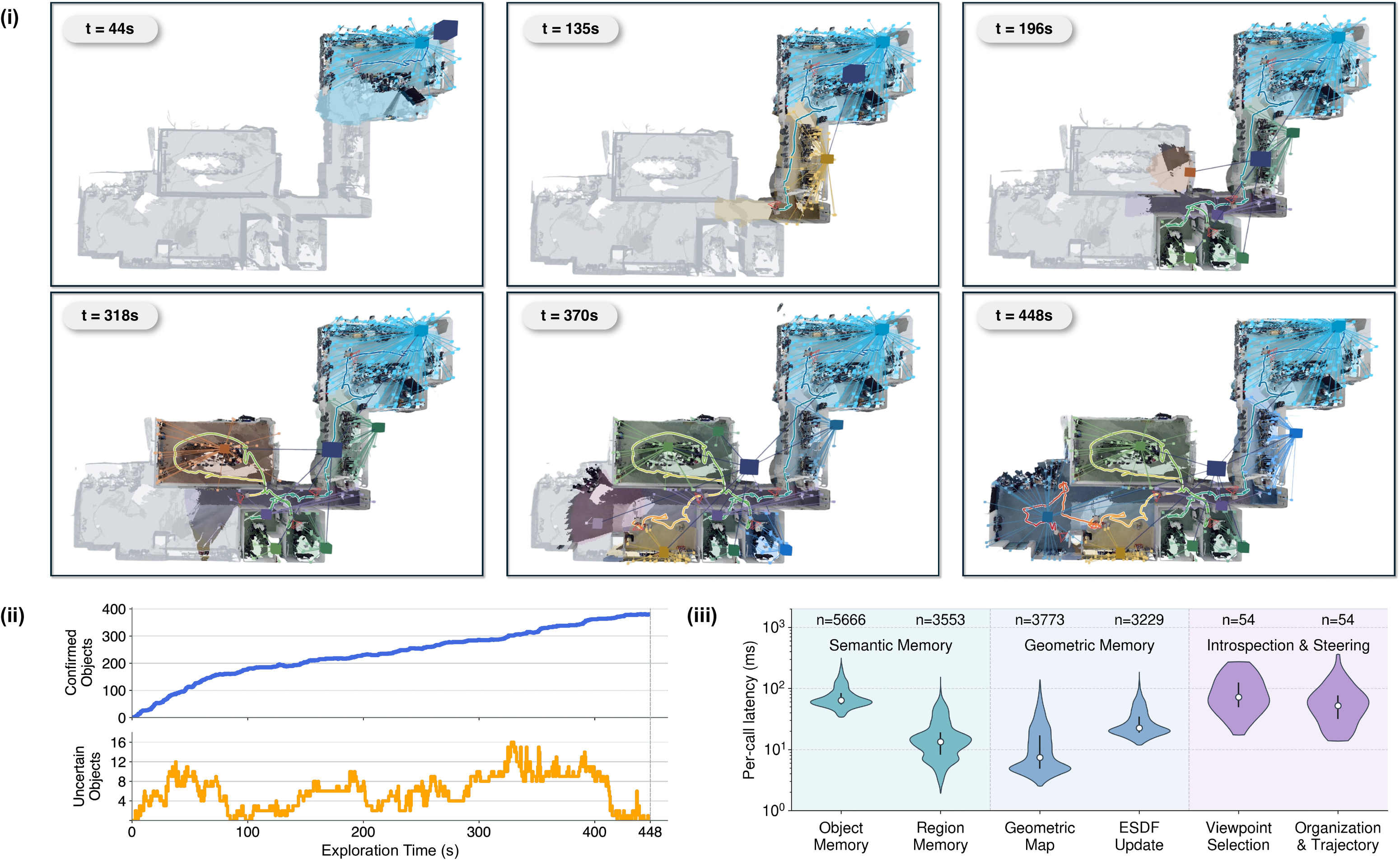}
    \caption{
        \textbf{Large-scale autonomous scene-memory construction in a previously unknown workplace.}
        (i) Temporal memory snapshots. (ii) Evolution of confirmed and uncertain object counts. (iii) Per-call computational latencies.
    }
    \label{fig:lab}
\end{figure*}

\subsection{Experimental Setup}

We evaluate seven previously unknown indoor scenes, four from MP3D~\cite{chang2017matterport3d} and three from Habitat-Matterport 3D (HM3D)~\cite{ramakrishnan2021hm3d} (Figs.~\ref{fig:s-exploration-scenes} and~\ref{fig:exploration-results}). The benchmark and ablations use five runs per scene (35 per configuration), paired by scene-specific initial robot state. All methods share sensing and motion settings, map resolution, the downstream scene-memory updater, the navigation interface, and the evaluator. Each baseline retains its own observation-selection policy.

RGB-D sensing uses a $640\times480$ resolution, a $79^\circ$ horizontal FoV, and a $5.0~\mathrm{m}$ range, alongside simulated $360^\circ$ LiDAR with the same range. Translational velocity, acceleration, and yaw rate are limited to $0.40~\mathrm{m/s}$, $0.80~\mathrm{m/s^2}$, and $0.60~\mathrm{rad/s}$, respectively. SMART samples candidate viewpoints within $3.0~\mathrm{m}$ with eight yaw directions. The existence and identity uncertainty thresholds are $\tau_{\mathrm{exist}}=0.82$ and $\tau_{\mathrm{id}}=0.28$, respectively. We estimate identity-uncertainty trends using up to 12 recent samples, with a minimum of four samples and a trend threshold of $\tau_{\mathrm{trend}}=0.0025$. Inter-region sequencing and intra-region viewpoint refinement use $\rho=0.2$ and $\gamma=0.75$, respectively. Episodes end when no executable sensing goal remains or the $900~\mathrm{s}$ time limit is reached.

The geometry-driven baselines are FUEL~\cite{fuel2021}, which explores frontiers with global tour optimization, and STAR-Searcher~\cite{starsearcher2024}, which targets unseen surfaces with global-to-local routing. The semantic-aware baselines are SeGuE~\cite{segue2025}, which ranks 200 reachable locations by semantic uncertainty, and SSMI~\cite{ssmi2023}, which scores camera-frontier candidates by semantic mutual information over a $32\times24$ ray grid with a $3.5~\mathrm{m}$ evaluation range. We reproduce the baselines from public code where available and from their papers otherwise, using common ground-robot sensing and execution interfaces.

We assess endpoint memory quality using the semantic and instance metrics in Sec.~\ref{sec:object-results}. For panoptic evaluation, predicted and ground-truth point clouds are voxel-downsampled at $0.1~\mathrm{m}$ before KNN assignment and instance matching. Exploration efficiency is measured by elapsed time and traveled distance. The scene-level mean uses the five repeated runs, and timeout counts are reported over all 35 runs.

\subsection{Exploration Benchmark}

\begin{figure*}[t]
    \centering
    \includegraphics[width=0.95\textwidth]{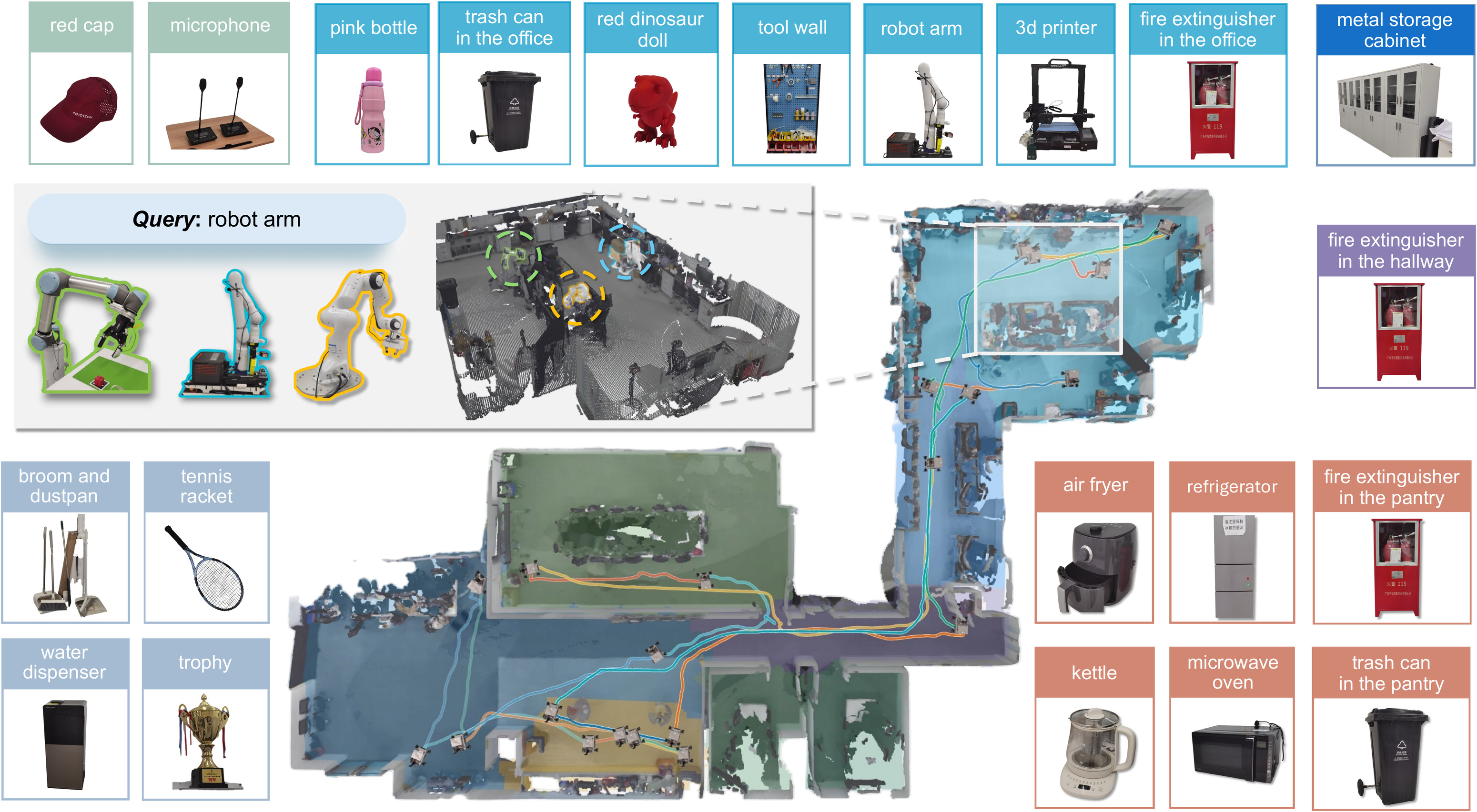}
    \caption{
        \textbf{Scene-memory reuse for language-conditioned navigation.}
        Retrieved objects and executed navigation trajectories in the workplace. Target label colors indicate functional-region membership.
    }
    \label{fig:lab-retrieval}
\end{figure*}

\begin{table}[t]
    \centering
    \caption{
        Sensing-demand ablation.
    }
    \label{tab:s-feedback-ablation}

    \setexperimenttable
    \setlength{\tabcolsep}{2.5pt}

    \begin{tabular}{@{}lccccccc@{}}
        \toprule
        \textbf{Variant}
        & \textbf{mIoU$^{\ast}$}
        & \textbf{PQ}
        & \textbf{SQ}
        & \textbf{RQ}
        & \textbf{mAP}
        & \makecell{\textbf{Time}\\(s)}
        & \makecell{\textbf{Path}\\(m)}\\
        \midrule

        Frontier Only
        & 0.1965
        & 0.1238
        & 0.7260
        & 0.1707
        & 0.1027
        & \textbf{194.7}
        & \textbf{64.9}\\

        w/o Surfaces
        & 0.2098
        & 0.1357
        & 0.7274
        & 0.1873
        & 0.1088
        & 237.2
        & 79.0\\

        w/o Objects
        & 0.2318
        & 0.1549
        & 0.7361
        & 0.2105
        & 0.1382
        & 282.8
        & 78.5\\

        \textbf{SMART}
        & \textbf{0.2526}
        & \textbf{0.1744}
        & \textbf{0.7405}
        & \textbf{0.2358}
        & \textbf{0.1582}
        & 303.4
        & 84.3\\

        \bottomrule
    \end{tabular}
\end{table}

SMART achieves the highest mean final PQ, mIoU$^{\ast}$, and mAP across the seven scenes, alongside the shortest travel distance and exploration time comparable to the fastest baseline (Table~\ref{tab:s-exploration-benchmark}). Relative to FUEL, SMART improves PQ, mIoU$^{\ast}$, and mAP by 25.6\%, 22.9\%, and 55.3\%, respectively, while reducing travel distance by 11.7\%. Relative to STAR-Searcher, the corresponding quality gains are 9.4\%, 13.5\%, and 29.0\%, with exploration time and distance reduced by 6.0\% and 18.0\%. As shown in Fig.~\ref{fig:exploration-results}, SMART reaches the best baseline's final mean mIoU$^{\ast}$ earlier in both scenes, whereas SeGuE and SSMI explore longer but achieve lower final memory quality.

SeGuE and SSMI exhaust the $900~\mathrm{s}$ time limit in 33 and 12 of the 35 trials, respectively, whereas SMART completes every trial within the time budget. Relative to SSMI, SMART improves PQ, mIoU$^{\ast}$, and mAP by 9.0\%, 13.6\%, and 18.8\%, while reducing exploration time by 47.9\% and travel distance by 54.9\%. Averaged across scenes, SMART requires $303.4~\mathrm{s}$ and $84.3~\mathrm{m}$.

Cell-wise semantic uncertainty may persist under noisy observations and does not explicitly identify which object memories require further evidence. Local viewpoint selection may also overlook opportunities to address multiple sensing demands from a single viewpoint. SMART instead derives demands from geometric frontiers, visually unobserved surfaces, and uncertain object memories, jointly selects viewpoints, and organizes observations using its evolving region structure. The following ablations evaluate these mechanisms.

\begin{figure*}[t]
    \centering
    \includegraphics[width=0.90\textwidth]{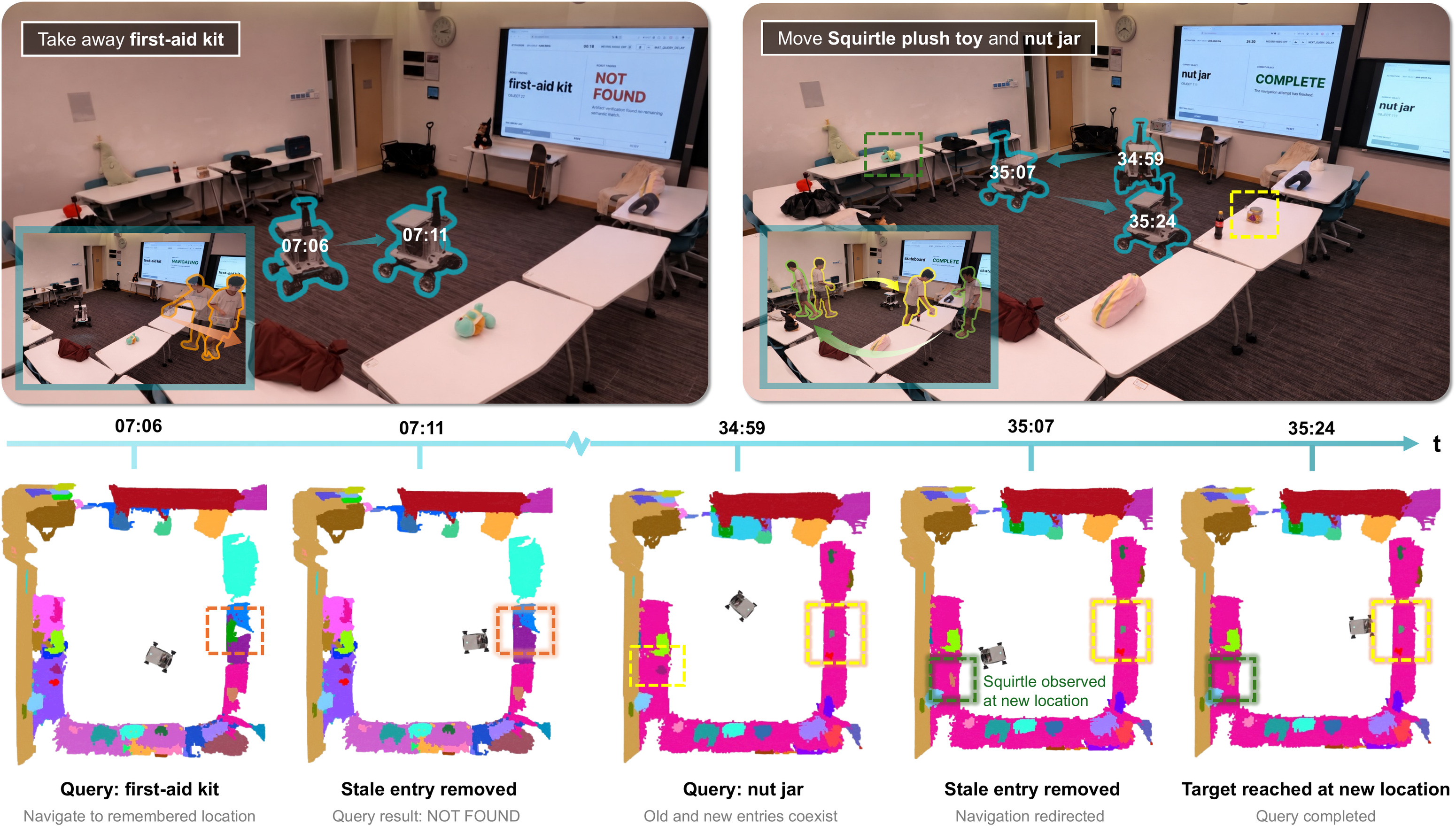}
    \caption{
        \textbf{Continuous scene-memory adaptation in a dynamic environment.}
        Online memory revisions following object removal (first-aid kit) and relocation (nut jar). Green outlines indicate the separately relocated Squirtle toy.
    }
    \label{fig:dynamic}
\end{figure*}

\subsection{Exploration Component Analysis}

\begin{table}[t]
    \centering
    \caption{
        Joint viewpoint selection ablation.
    }
    \label{tab:s-viewpoint-ablation}

    \setexperimenttable
    \setlength{\tabcolsep}{1.75pt}
    \begin{tabular}{@{}lccccccc@{}}
        \toprule
        \textbf{Variant}
        & \textbf{mIoU$^{\ast}$}
        & \textbf{PQ}
        & \textbf{SQ}
        & \textbf{RQ}
        & \textbf{mAP}
        & \makecell{\textbf{Time}\\(s)}
        & \makecell{\textbf{Path}\\(m)}\\
        \midrule
        Clustered Views
        & 0.2434
        & 0.1647
        & \textbf{0.7424}
        & 0.2217
        & 0.1474
        & 330.0
        & 95.2\\
        \textbf{SMART}
        & \textbf{0.2526}
        & \textbf{0.1744}
        & 0.7405
        & \textbf{0.2358}
        & \textbf{0.1582}
        & \textbf{303.4}
        & \textbf{84.3}\\
        \bottomrule
    \end{tabular}
\end{table}

\begin{table}[t]
    \centering
    \caption{
        Observation organization ablation.
    }
    \label{tab:s-route-ablation}

    \setexperimenttable
    \setlength{\tabcolsep}{1.75pt}
    \begin{tabular}{@{}lccccccc@{}}
        \toprule
        \textbf{Variant}
        & \textbf{mIoU$^{\ast}$}
        & \textbf{PQ}
        & \textbf{SQ}
        & \textbf{RQ}
        & \textbf{mAP}
        & \makecell{\textbf{Time}\\(s)}
        & \makecell{\textbf{Path}\\(m)}\\
        \midrule

        Nearest
        & 0.2300
        & 0.1587
        & 0.7357
        & 0.2156
        & 0.1392
        & 338.2
        & 103.6\\

        Viewpoint-TSP
        & 0.2457
        & 0.1665
        & 0.7397
        & 0.2253
        & 0.1464
        & 318.5
        & 107.9\\

        w/o Local-Ref
        & 0.2437
        & 0.1603
        & 0.7394
        & 0.2170
        & 0.1417
        & 314.5
        & 104.9\\

        \textbf{SMART}
        & \textbf{0.2526}
        & \textbf{0.1744}
        & \textbf{0.7405}
        & \textbf{0.2358}
        & \textbf{0.1582}
        & \textbf{303.4}
        & \textbf{84.3}\\

        \bottomrule
    \end{tabular}
\end{table}

\subsubsection{Sensing Demand Sources}

We ablate three sensing-demand sources to assess whether memory introspection improves scene understanding beyond geometric coverage (Table~\ref{tab:s-feedback-ablation}). These sources are geometric frontiers ($\mathcal{Y}^{f}$), unobserved surfaces ($\mathcal{Y}^{u}$), and uncertain objects ($\mathcal{Y}^{o}$). Compared with \emph{Frontier Only}, which terminates earlier with lower memory quality, the full method improves PQ, mIoU$^{\ast}$, and mAP by 40.9\%, 28.5\%, and 54.0\%, respectively, at an additional cost of $108.7~\mathrm{s}$ in exploration time and $19.4~\mathrm{m}$ in travel distance.

Adding unobserved-surface demands to the \emph{w/o Surfaces}\ variant improves PQ, mIoU$^{\ast}$, and mAP by 28.5\%, 20.4\%, and 45.4\%, respectively, at an additional cost of $66.2~\mathrm{s}$ and $5.3~\mathrm{m}$. Adding uncertain-object demands to the \emph{w/o Objects}\ variant improves the same metrics by 12.6\%, 9.0\%, and 14.5\%, with increases of $20.6~\mathrm{s}$ and $5.8~\mathrm{m}$. These results demonstrate that targeted observations of unobserved surfaces and uncertain objects provide complementary evidence for memory completeness and reliability beyond geometric coverage alone.

\subsubsection{Joint Viewpoint Selection}

To isolate the effect of shared demand coverage, we replace joint set-cover viewpoint selection with spatially clustered viewpoint sampling (\emph{Clustered Views}) while retaining the downstream observation organization. As shown in Table~\ref{tab:s-viewpoint-ablation}, joint selection reduces mean exploration time and travel distance by 8.1\% and 11.4\%, respectively, while improving PQ by 5.9\%. Joint coverage therefore reduces travel while improving final memory quality.

Figure~\ref{fig:s-exploration-compute} further compares computational costs across two MP3D scenes. The per-scene median number of selected viewpoints ranges from 9 to 14 for SMART, compared with 37 to 42 for \emph{Clustered Views}. Median viewpoint-selection latency ranges from 15.1 to $19.9~\mathrm{ms}$ for SMART and from 115.8 to $119.4~\mathrm{ms}$ for \emph{Clustered Views}. Joint coverage therefore produces more compact viewpoint sets and reduces viewpoint-selection overhead, complementing its improvements in exploration efficiency.

\subsubsection{Region-Guided Observation Planning}

We evaluate the region hierarchy against two flat ordering policies operating on the selected viewpoints: a global traveling-salesman tour (\emph{Viewpoint-TSP}) and a greedy nearest-viewpoint strategy (\emph{Nearest}). We additionally retain inter-region sequencing while disabling intra-region viewpoint refinement (\emph{w/o Local-Ref}).

Relative to the flat ordering policies, the full two-level organization reduces mean exploration time by 4.7--10.3\% and travel distance by 18.6--21.9\% (Table~\ref{tab:s-route-ablation}). Inter-region sequencing alone already reduces time and travel compared with \emph{Viewpoint-TSP}, while intra-region refinement further reduces time by 3.5\% and distance by 19.6\% relative to \emph{w/o Local-Ref}. These results show that inter-region sequencing improves observation organization, while local viewpoint refinement further reduces travel under coverage constraints.
\par

\section{Real-World Experiments}
\label{sec:deployment}

We evaluate autonomous memory construction and reuse in a workplace, functional region organization in an open-plan home, and continuous memory adaptation in a changing environment. All experiments used an AgileX SCOUT MINI with a Livox Mid-360 LiDAR and an Orbbec Gemini 336L RGB-D camera. Computation ran onboard an Intel Core Ultra 9 275HX CPU and an NVIDIA GeForce RTX 5090 Laptop GPU. Fast-FoundationStereo~\cite{fastfoundationstereo2026} supplied depth for memory updates, and FAST-LIO2~\cite{fastlio2} provided localization. Translational speed, acceleration, and yaw rate were limited to $0.30~\mathrm{m/s}$, $0.50~\mathrm{m/s^2}$, and $0.50~\mathrm{rad/s}$, respectively.

Each mission spans initial exploration and subsequent language-conditioned navigation until the final query, with the same memory continuously updated without resets. Object retrieval filters non-structural candidates using relevance and cosine similarity thresholds of 0.80 and 0.05, respectively, and ranks the remaining candidates by query similarity. Relevance uses a two-way softmax over the query and highest canonical-category logits with the SigLIP2 scale and bias. For region-constrained queries, Qwen3-VL-4B-Instruct-FP8~\cite{qwen3vl2025} separates object and region constraints to restrict retrieval to relevant functional regions. We manually scored queries against the scene at completion. Success required reaching the correct object's executable observation viewpoint after retrieval or returning \textit{Not Found} when the environment contained no matching object.

\subsection{Large-Scale Autonomous Memory Construction and Reuse}
\label{sec:lab}

We first evaluated SMART in a previously unknown $18.0\times26.5~\mathrm{m}$ workplace with repeated object categories across laboratories, offices, and a shared pantry connected by corridors. Guided by its evolving memory, the robot traveled $114.3~\mathrm{m}$ in $448~\mathrm{s}$ and confirmed 380 objects across nine functional regions (Fig.~\ref{fig:lab}(i)). As uncertain entries appeared, targeted re-observations supplied evidence to confirm valid entries or discard unsupported hypotheses. The number of objects flagged as uncertain fell to zero by the end of autonomous acquisition (Fig.~\ref{fig:lab}(ii)).

Online memory maintenance ran thousands of times with a median latency below $65~\mathrm{ms}$ (Fig.~\ref{fig:lab}(iii)). Across 54 active-sensing decision cycles, median viewpoint-selection and observation-organization latencies were $72.2~\mathrm{ms}$ and $52.3~\mathrm{ms}$, respectively. Each cycle took less than $0.45~\mathrm{s}$. These latencies supported continuous memory maintenance and on-demand sensing as the memory grew.

SMART reused the memory for language-conditioned navigation (Fig.~\ref{fig:lab-retrieval}). Queries for similar objects across distant regions relied on fine-grained object semantics and regional context. The robot completed all 21 tasks while updating the memory during the 20.8-min mission.

\subsection{Functional Region Organization in Open-Plan Spaces}
\label{sec:home}

We further evaluated SMART in a $7.0\times5.6~\mathrm{m}$ furnished home, where the kitchen, living area, and bedroom share continuous free space without explicit physical boundaries. During approximately $100~\mathrm{s}$ of initial self-refinement, including an in-place rotation, the robot traveled $11.5~\mathrm{m}$ and constructed a memory of 80 objects and four functional regions (Fig.~\ref{fig:home}A,B). SMART distinguished the three connected functional zones and the enclosed bathroom, assigning objects to their corresponding regions.

The robot reused and updated the memory across 16 navigation requests, including category-only (\emph{microwave oven}), attribute-specified (\emph{turtle-shaped toy}), and region-specified (\emph{tissue box in the bedroom}) targets. Region membership distinguished the bedroom tissue box from similar instances in the kitchen and bathroom (Fig.~\ref{fig:home}C, queries XIII--XV). The robot completed all 16 requests in the 6.0-min mission. The tissue-box queries illustrate how functional region memory resolves spatial ambiguity.

\subsection{One-Hour Dynamic Memory Adaptation}
\label{sec:dynamic}

To evaluate continuous memory adaptation under repeated environmental changes, we conducted a one-hour experiment. The robot executed 184 language-conditioned navigation queries over 18 distinct targets in randomized order. The targets included visually similar backpacks distinguished by color and toys with overlapping appearance and semantics. During the mission, nine objects underwent 22 unannounced changes, including 20 relocations, one removal, and one reintroduction.

Figure~\ref{fig:dynamic} shows two cases of online memory revision. During an active query, the first-aid kit was removed while the robot was navigating to its remembered location. Observations of the cleared location provided negative existence evidence, so the robot removed the obsolete entry and returned \textit{Not Found} before the kit was reintroduced.

The robot observed the relocated nut jar at its new location during another task. As the former location had not yet been re-observed, the memory temporarily retained entries for both locations. When a later query led the robot there, new evidence invalidated the stale entry, and the updated memory redirected the robot to the jar's new location within the same query.

Of the 184 queries, 175 succeeded (95.1\%). Failures included missed or incorrect retrievals, incorrect destinations, and one case in which human traffic prevented the robot from reaching the target. These results demonstrate that SMART can continuously maintain and reuse the same scene memory under repeated environmental changes without resets.
\par

\section{Conclusion}
\label{sec:discussion}

This work presents SMART, a self-refining scene memory that continuously constructs, maintains, and refines spatial-semantic knowledge through closed-loop interaction with the environment. Through efficient instance encoding and reliable object--region memory consolidation, SMART maintains an evolving representation whose internal uncertainties and spatial structure directly guide subsequent sensing. Simulation experiments demonstrate improvements in memory quality, processing efficiency, and exploration efficiency. Physical deployments validate continuous memory construction and adaptation across large-scale, open-plan, and dynamically changing environments. These results highlight a shift in the role of scene memory from a passive record of observations to an active core that steers robot perception and behavior, providing a foundation for sustained robot autonomy.

The current framework primarily maintains object--region relationships, and its reliability remains constrained by upstream perception quality. Future work will explore richer relational representations and more robust perceptual models to support complex spatial reasoning and compositional language queries. Beyond navigation, self-refining scene memory could also support manipulation and human--robot collaboration, where robots must continuously update their understanding of changing environments and actively acquire evidence for subsequent decisions.

\begingroup
\linespread{0.97}
\bibliography{references}
\endgroup
\bibliographystyle{IEEEtran}

\end{document}